# Landsat-LeJEPA: Temporal Generalization for Historical Land Cover Mapping with Contemporary Reference Data

Tackang Yang[1,2], Youngryel Ryu[1,2,3,4*], Sungchan Jeong[5,6], Changhyun Choi[4], Wonseok Choi[4], Jooseo Lee[3], Seongwoo Jo[3], Ryoungseob Kwon[1]

1 Interdisciplinary Program in Landscape Architecture, Seoul National University, Seoul, Republic of Korea

2 Integrated Major in Smart City Global Convergence, Seoul National University, Seoul, Republic of Korea

3 Department of Landscape Architecture and Rural Systems Engineering, Seoul National University, Seoul, Republic of Korea

4 Research Institute of Agriculture and Life Sciences, Seoul National University, Seoul, Republic of Korea

5 NASA Postdoctoral Program Fellow, NASA Ames Research Center, Moffett Field, CA, USA

6 Earth Science Division, NASA Ames Research Center, Moffett Field, CA, USA

* Corresponding author:

Youngryel Ryu

Department of Landscape Architecture and Rural Systems Engineering, Seoul National

University, Seoul 08826, Republic of Korea

Email: yryu@snu.ac.kr

# Abstract

If models trained on contemporary data can be applied to the past, four decades of Landsat imagery could enable mapping of variables lacking historical reference data. However, differences in Landsat sensors and acquisition conditions can alter surface reflectance even when the land surface remains unchanged, limiting the temporal generalization of mapping models. To address the challenge of temporal generalization, we applied self-supervised pretraining, a technique commonly used in Earth observation foundation models to learn features reusable across downstream tasks. We introduce Landsat-LeJEPA, a model that uses self-supervised pretraining to transform Landsat surface reflectance into temporally consistent pixel-level features, termed representations. These representations can serve as inputs to downstream tasks. We generated 128-dimensional annual representation maps at 30 m resolution across the Korean Peninsula for 1984–2023. We evaluated temporal generalization using the Republic of Korea’s national reference maps of seven land cover classes for 1989, 1999, 2010, and 2019. We trained classifiers on the 2019 reference data and applied them without retraining to the three earlier years. We compared three inputs independently derived from Landsat surface reflectance for land cover classification: Landsat-LeJEPA representations, features obtained by fitting time series with the COntinuous Monitoring of Land Disturbance (COLD) algorithm, and time-series spectral metrics summarizing surface reflectance observations within a year. Over the longest transfer interval (2019 to 1989), Landsat-LeJEPA representations yielded nearly identical macro-averaged F1 (macro-F1) scores for classifiers trained in 1989 and 2019 (60.2% versus 59.4%). Landsat-LeJEPA substantially outperformed both conventional inputs after transfer, as macro-F1 fell from 64.2% to 49.7% with COLD features and from 62.2% to 36.9% with time-series spectral metrics. By providing temporally consistent inputs across four decades of the Landsat archive, Landsat-LeJEPA enabled a land cover classifier trained on contemporary reference data to generalize across three Landsat sensor generations, suggesting historical mapping as another use of Earth observation foundation models.

**Keywords:** Landsat, temporal generalization, self-supervised learning, JEPA, cross-sensor harmonization, historical mapping, geospatial foundation models

# 1. Introduction

Can we map the past using contemporary reference data? Neural networks have been widely used to map land surface variables from optical satellite surface reflectance, including gross primary productivity, canopy height, tree species, and land cover (Choi et al., 2026; Lee et al., 2025; Su et al., 2026; Wang et al., 2026). A key characteristic of these approaches is their reliance on training datasets composed of paired input and reference data, with mapping performance depending strongly on data quality. For long-term mapping, however, high-quality reference data are relatively scarce for earlier periods, making it difficult to train mapping models applicable to those periods. Historical mapping with contemporary reference data therefore requires *temporal generalization*, whereby models trained in one period remain applicable to other periods (Filippelli et al., 2024; Woodcock et al., 2001).

Temporal generalization in satellite-based mapping depends in part on the comparability of input data. Surface reflectance from satellites can vary across sensors and over time because of differences in sun-sensor viewing geometry (Nagol et al., 2015), orbital drift (Jeong et al., 2024; Roy et al., 2020; Zhang and Roy, 2016), spectral response functions (Roy et al., 2016a; Steven et al., 2003), point spread functions and adjacency effects (Choi et al., 2025), and atmospheric correction methods (Ju et al., 2012). Accounting for sensor and acquisition differences is particularly important for exploiting the Landsat 5-9 archive, which provides multispectral Earth observations at 30 m resolution from 1984 to the present through a succession of sensors (Wulder et al., 2022). For example, nearly simultaneous observations by Landsat 7 and Landsat 8 showed systematically lower surface reflectance in the visible bands and higher surface reflectance in the near-infrared band for Landsat 8 (Holden and Woodcock, 2016). Surface reflectance also differed with viewing direction in areas where adjacent Landsat orbital paths overlap (Roy et al., 2016b). Extensive efforts have focused on improving the comparability of Landsat surface reflectance for long-term analyses (Berner et al., 2020; Berner and Goetz, 2022; Kong et al., 2023). The U.S. Geological Survey (USGS) has improved radiometric calibration and geolocation through Landsat Collection 2 processing (Crawford et al., 2023). Research approaches to reflectance harmonization have included the normalization of viewing geometry (Roy et al., 2016b), cross-sensor transformations of surface reflectance to a reference sensor (Roy et al., 2016a), and the alignment of Landsat imagery with a well-calibrated reference instrument such as the Moderate Resolution Imaging Spectroradiometer (MODIS) (Che et al., 2021; Houborg and McCabe, 2018). Time-series algorithms provide a complementary approach by using repeated observations to reduce noise while retaining temporal patterns and changes in spectral trajectories (Kennedy et al., 2010; Zhu et al., 2020; Zhu and Woodcock, 2014). Despite these advances, cross-sensor differences can persist in Landsat surface reflectance (Jensen et al., 2026), and mapping models can still exhibit bias when transferred across periods using inputs derived from fitted time series (Filippelli et al., 2024).

Representation learning offers another way to construct comparable inputs for long-term satellite-based mapping. A representation is a vector of features that a model derives from an observation. Representation learning determines how observations are transformed into these features, which can serve as inputs to downstream models (Bengio et al., 2013). These features can be learned jointly with a mapping model using reference data, or learned through self-supervised learning before the downstream model is fitted. In self-supervised learning, training targets are derived from the data, so the construction of training examples and the learning objective shape what the representations encode (Balestriero et al., 2023). For example, pairing observations of the same location acquired under different conditions and training a model to produce similar representations can encourage the model to become less sensitive to differences between those observations (Federici et al., 2020; Tian et al., 2020). Manas et al. (2021) constructed pairs of Sentinel-2 images from the same locations in different seasons and used separate learning objectives to learn both seasonally varying and seasonally invariant information. Stewart et al. (2023) assembled Landsat observations from four seasons within each sensor-specific dataset and trained a model to bring together representations of the same location across seasons while separating those of different locations. For long-term Landsat-based mapping, overlapping satellite missions provide an opportunity to pair observations of the same locations acquired by different sensors within the same year. We expect that learning from these paired observations can make representations more comparable across decades by reducing sensitivity to sensor and acquisition differences while retaining features about surface properties.

Representation learning that requires reproducing pixel values may preserve sensor- and acquisition-specific details in the learned representations. For satellite imagery, this is because surface reflectance contains features about surface properties together with variations associated with sensors and acquisition conditions. Conventional reconstruction-based self-supervised methods, such as masked autoencoders (He et al., 2021), may therefore be less suited to learning temporally comparable representations. The Joint-Embedding Predictive Architecture (JEPA), on the other hand, learns informative and predictable representations by predicting the representation of one observation from that of another (LeCun, 2022). Because the representations being predicted are also learned, JEPA does not require the prediction targets to reproduce every detail of the original pixel values (Assran et al., 2023). Building on JEPA, Balestriero and LeCun (2025) recently introduced Latent-Euclidean JEPA (LeJEPA), which supports stable training without many of the heuristic techniques used in earlier JEPA-based models.

In this study, we designed Landsat-LeJEPA, a novel neural network architecture based on LeJEPA that produces representation maps from four decades of Landsat imagery (1984–2023) for downstream mapping. We trained the model on paired Landsat image sequences constructed from images acquired over the same area on different dates within a one-year window, using different sensors where available, and generated annual representation maps across the Korean Peninsula for 1984-2023. We selected land cover mapping to evaluate temporal generalization because it was one of the few downstream tasks for which we had reference data spanning the Landsat sensor generations included in our evaluation. We addressed three questions. (1) Do Landsat-LeJEPA representations of the same land surface remain consistent across three Landsat sensor generations while retaining information useful for downstream mapping? (2) Does a land cover classifier trained on recent reference data with Landsat-LeJEPA representations as input keep its accuracy when applied unchanged to imagery acquired up to three decades earlier? (3) Once the inputs are consistent across years, what factors still limit temporal generalization?

# 2. Methods

## *2.1 Landsat-LeJEPA*

To improve temporal generalization in Landsat-based mapping tasks, we designed Landsat-LeJEPA. Landsat-LeJEPA is a neural network that can be trained in a self-supervised manner (Balestriero et al., 2023) and produces pixel-level representations that can be used as inputs to various downstream tasks. We used a Landsat image sequence consisting of images acquired over the same area on different dates within a one-year window as the basic processing unit of Landsat-LeJEPA. The rationale for this choice was that a Landsat image sequence can provide additional information about the surface properties contributing to the surface reflectance signal, whose individual contributions are difficult to distinguish from a single Landsat image (Song et al., 2007, 2002). We further aimed for the learned representations of Landsat-LeJEPA to be agnostic to the observation conditions and sensor specifications of Landsat imagery, as these factors can hinder temporal generalization (Filippelli et al., 2024; Woodcock et al., 2001). Overall, there are three major components in Landsat-LeJEPA: *intra-sequence prediction*, *cross-sequence prediction*, and a *summarizer* (Figure 1). We describe the three components below, with further details of the training data curation, model architecture, and implementation provided in Section S1.

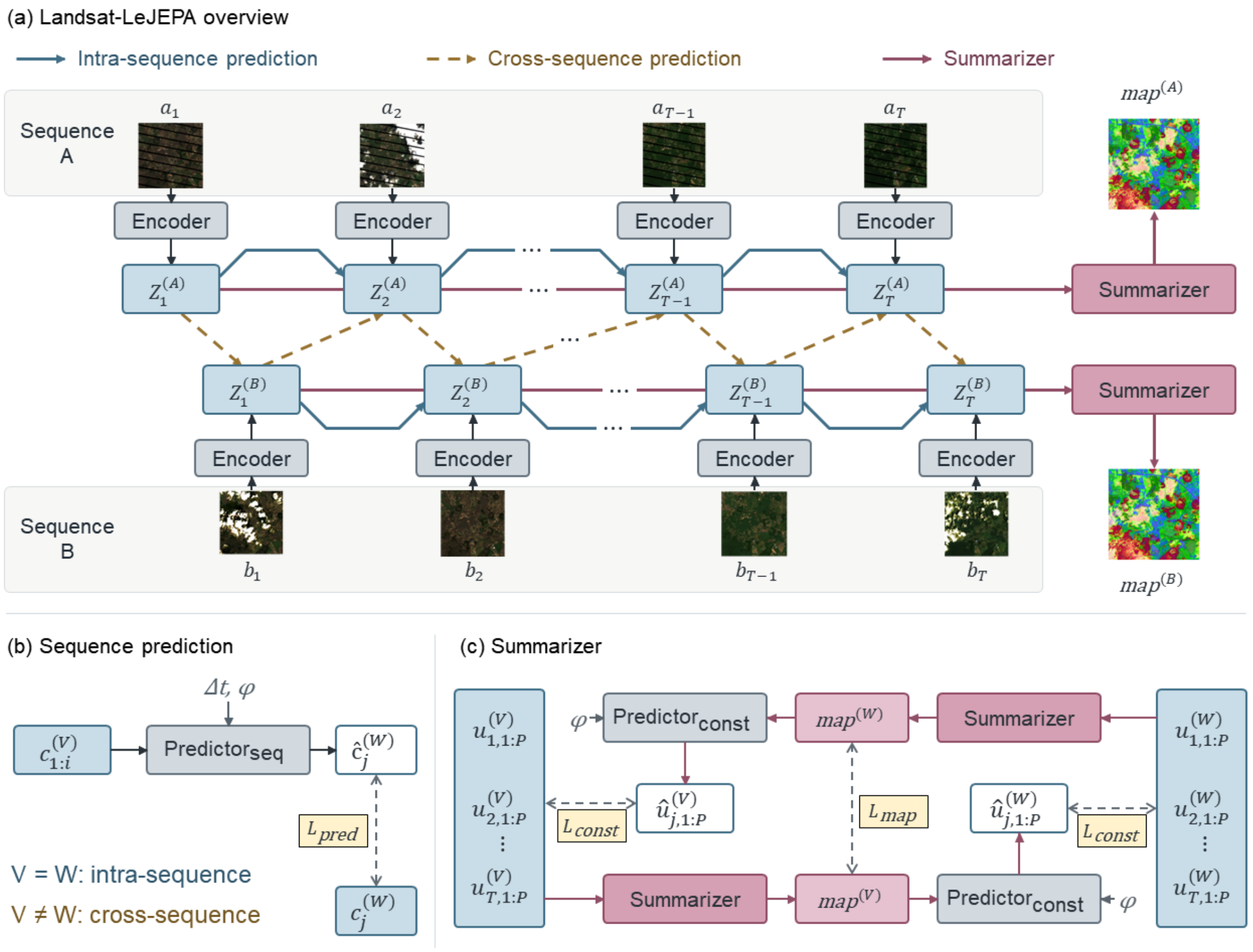

**Figure 1** Architecture of Landsat-LeJEPA. (a) Overview of intra-sequence prediction, cross-sequence prediction and the summarizer. Sequences $A$ and $B$ consist of different Landsat images acquired over the same area within a common one-year window. The same index in the two sequences indicates the acquisition order within the sequence but does not imply the same acquisition date. The summarizer produces a separate representation map for each sequence. (b) Detailed structure of sequence prediction using image-level representations, conditioned on the time interval and the target image’s calendar time. (c) Detailed structure of the summarizer, showing the summarized representation maps and constituent predictor. All symbols are defined in Section 2.1.

To learn representations that remain predictive across acquisition dates, we incorporated intra-sequence prediction and cross-sequence prediction. In intra-sequence prediction, the model uses the representations of preceding images to predict the representation of a later image in the same sequence. In cross-sequence prediction, the model uses the representations of images in one sequence to predict the representation of a later image in the other sequence. For each training sample, we constructed two Landsat image sequences of length $T$ within a randomly selected one-year window between 1984 and 2023 (Section S1.1). We randomly sampled images acquired on distinct dates without requiring regular acquisition intervals or observations from any particular season. During periods of overlapping satellite observations, we constructed one sequence from each sensor, pairing Landsat 5 with Landsat 7 (1999–2011) and Landsat 7 with Landsat 8/9 (2013–2023). We grouped Landsat 8 and 9 because of the similar designs of their sensors. During periods with only Landsat 4/5 (1984–1999) or Landsat 7 (2011–2013), we randomly sampled $2T$ images from the same one-year window and divided them at random into two sequences of $T$ images each. The two sequences shared no images, and the images within each sequence were ordered by acquisition date. Both prediction tasks encourage the shared encoder to rely on features shared across observations and reduce its reliance on features specific to individual acquisition conditions. When the two sequences contain observations from different sensors, cross-sequence prediction further encourages the learned representations to be agnostic to sensor specifications. For the implementation, we adopted the encoder-predictor framework of LeWorldModel (Maes et al., 2026) to extend LeJEPA to learning from sequence data. We denoted the two sequences as $A$ and $B$. Individual images in sequences $A$ and $B$ were denoted by lowercase $a$ and $b$, respectively:

$$A = a_{1:T}, \qquad B = b_{1:T} \tag{1}$$

Then, the shared encoder maps each image in the two sequences to a representation:

$$Z_i^{(A)} = encoder(a_i), \qquad Z_i^{(B)} = encoder(b_i), \quad i \in \{1, \cdots, T\} \tag{2}$$

We used a Vision Transformer (ViT) as the encoder (Dosovitskiy et al., 2021). The encoder output $Z$ consists of one image-level representation ($c$) and $P$ pixel-level representations ($u$), where $P$ is the total number of pixels in each image. Here, the image-level representation $c$ is obtained by passing the output class token of ViT through a projection head, whereas the pixel-level representations $u$ are the output pixel tokens of ViT (Section S1.2):

$$Z_i^{(V)} = \left[ c_i^{(V)}, u_{i,1}^{(V)}, \cdots, u_{i,P}^{(V)} \right], \quad V \in \{A, B\}, \quad i \in \{1, \cdots, T\} \tag{3}$$

The predictor receives the image-level representations of the earlier images and predicts the image-level representation of the later image. We adapted the action-conditioned causal Transformer of LeWorldModel (Maes et al., 2026) as the predictor, using temporal information instead of action (Section S1.3). We denoted the predictor for intra- and cross-sequence prediction as $predictor_{seq}$. As the temporal information, we used the time interval ($\Delta t$) between the source and target images and the calendar time ($\varphi$) of the target image, defined as the time in years elapsed since 1 January of the year in which the earliest image in either sequence was acquired:

$$\hat{c}_j^{(W)} = predictor_{seq} \left( c_{1:i}^{(V)}; \Delta t_{i \to j}, \varphi_j^{(W)} \right), \quad V, W \in \{A, B\}, \quad i, j \in \{1, \cdots, T\} \tag{4}$$

Here, $V$ and $W$ denote sequence $A$ or $B$ and serve as the source and target sequences, respectively. The indices $i$ and $j$ identify images within those sequences. Intra-sequence prediction uses the same sequence ($V = W$), whereas cross-sequence prediction uses different sequences ($V \neq W$). For cross-sequence prediction, index $j$ identifies the first image of the other sequence acquired after the source image $i$. For intra- and cross-sequence prediction, we defined the prediction loss ($L_{pred}$) as the mean squared error (MSE) between the predicted and target image-level representations:

$$L_{pred} = MSE(\hat{c}_j, c_j), \quad j \in \{1, \cdots, T\} \tag{5}$$

To summarize the learned representations of a Landsat image sequence, we incorporated a summarizer that produces a summarized representation map of each sequence. The summarizer is a per-pixel Transformer that receives all pixel-level representations together with the corresponding calendar time of each image (Section S1.4):

$$map^{(V)} = summarizer\left(u_{1:T,1:P}^{(V)}; \varphi_{1:T}^{(V)}\right), \quad V \in \{A, B\} \tag{6}$$

We guided the learning of summarized representation maps through two requirements, aiming to summarize a spatial extent over a period rather than a particular set of images. First, the summarized representation map of one sequence should match that of the other sequence. We encouraged the two sequences to yield similar representations of the same area within a given one-year window despite differences in acquisition dates and sensors. No matching constraint was imposed between summarized representation maps from different one-year sampling windows, allowing representations to vary with changes in land surface conditions. The corresponding loss for the first requirement is:

$$L_{map} = MSE\left(map^{(W)}, map^{(V)}\right), \quad V \neq W, \quad V, W \in \{A, B\} \tag{7}$$

Second, the summarized representation map should preserve the content of the observations it summarizes. We encouraged this by requiring that the pixel-level representations of individual images be predictable from the summarized representation map and the corresponding calendar time. We selected target images from the other sequence to encourage the map to preserve information that remains predictive across different observations of the same spatial extent and period. For this prediction, we used a constituent predictor ($predictor_{const}$), a per-pixel network that receives the summarized representation map of one sequence together with the calendar time of a target image in the other sequence and outputs the pixel-level representations of that image (Section S1.3):

$$\hat{u}_{j,1:P}^{(W)} = predictor_{const}\left(map^{(V)}; \varphi_{j}^{(W)}\right), \quad V \neq W, \quad V, W \in \{A, B\}, \quad j \in \{1, \cdots, T\} \tag{8}$$

The corresponding loss for the second requirement is:

$$L_{const} = MSE\left(\hat{u}_j, u_j\right), \quad j \in \{1, \cdots, T\} \tag{9}$$

To prevent representation collapse of Landsat-LeJEPA during training, we incorporated Sketched Isotropic Gaussian Regularization (SIGReg) following LeJEPA (Balestriero and LeCun, 2025). Training of JEPA-based models can fail because the encoder can map every image to nearly identical or low-dimensional representations, which is a shortcut to minimizing the prediction loss. SIGReg prevents such shortcut solutions by requiring the representations in each training batch to follow an isotropic Gaussian distribution, with equal variance in every direction (Balestriero and LeCun, 2025). In Landsat-LeJEPA, the representations that can collapse are the image-level representation (Eq. 5) and the summarized representation map (Eq. 7), so we applied SIGReg to both. Following the total loss of LeJEPA, which balances a prediction term against the isotropic Gaussian term with a single hyperparameter $\lambda$, the total loss of Landsat-LeJEPA consists of the four prediction losses and the two SIGReg terms, as follows:

$$L = (1 - \lambda)\frac{\left(L_{intra} + L_{cross} + L_{map} + L_{const}\right)}{4} + \lambda\frac{SIGReg(c) + SIGReg(map)}{2} \tag{10}$$

Here, $L_{pred}$ (Eq. 5) is split into $L_{intra}$ for intra-sequence prediction and $L_{cross}$ for cross-sequence prediction. The four prediction losses and the two SIGReg terms were simply averaged within each group rather than individually weighted, leaving $\lambda$ as the only tunable hyperparameter for the loss function.

## *2.2 Generating Landsat-LeJEPA annual representation maps*

To generate annual representation maps, we applied the trained encoder and summarizer of Landsat-LeJEPA to Landsat images acquired in each year from 1984 to 2023. We selected up to 12 images acquired within the year to construct one input sequence, maintaining consistency with the training setup. We applied the following selection to distribute observations across the year while accommodating differences in image availability. For each $16 \times 16$ pixel window, candidate images had at least half of the window pixels flagged as clear, water or snow in the quality assessment band, and the selection below was made separately for each window. When multiple candidates shared an acquisition date, only the first was retained. We first selected the candidate with the highest valid-pixel fraction from each month with available observations. If fewer than 12 images were selected, we added the remaining candidates in descending order of valid-pixel fraction until 12 images were selected or all candidates were used. This procedure prioritized monthly coverage but did not guarantee observations in every season. The selected images were ordered by acquisition time. The trained encoder and summarizer then converted the sequence into a 128-dimensional summarized representation at each pixel, following Section 2.1. Unlike training, map generation used only one sequence. The summarizer received calendar time measured from 1 January of the corresponding year.

To avoid visible seams between neighboring windows, we combined overlapping outputs using a weighted average. We generated the maps separately for $1^\circ \times 1^\circ$ tiles, including an approximately 9 km margin around each tile. Within the tile, we placed windows at a stride of six pixels and used only the central $8 \times 8$ pixels. The retained center blocks of windows therefore overlapped by two pixels. At the outer boundaries of the tile and its margin, the input images were mirror-padded by four pixels so that boundary pixels could also be included in the retained blocks. Within each retained block, we applied two-dimensional Hann weighting (Pielawski and Wählby, 2020). The weights decreased symmetrically from approximately 0.94 at the central four pixels to 0.11 at the middle of each edge and 0.014 at the corners. Where pixels overlapped, we calculated the weighted average of their representation values. To mosaic the tiles for analysis, we removed the approximately 9 km margins and merged the remaining $1^\circ \times 1^\circ$ maps. The removed margins included the outer boundaries affected by input padding.

To reduce storage requirements, we stored the annual representation maps as 8-bit integers. Representation values were multiplied by 16, rounded and clipped to $[-127,127]$. Dividing the stored values by 16 recovered the quantized representations, with a maximum rounding error of 1/32 for values that were not clipped. The value -128 was reserved for pixels with no observation flagged as clear, water or snow among the selected images. A companion layer recorded the number of such observations at each pixel.

## *2.3 Experiments*

### *2.3.1 Evaluation of temporal generalization through land cover classification*

To evaluate the temporal generalization of Landsat-LeJEPA, we conducted land cover mapping experiments using the annual representation maps. We used four Level-1 national land cover reference datasets of the Republic of Korea representing 1989, 1999, 2010, and 2019 (Ministry of Climate, Energy and Environment, n.d.; Section S2.1), which contain seven land cover classes (built-up land, agricultural land, forest, grassland, wetland, barren land, and water) at 30 m resolution (Table

S1). Independent nationwide accuracy estimates were unavailable to us for the four Level-1 reference maps. We trained a softmax regression classifier (linear probing) on the 2019 reference data and applied it unchanged to the annual representation maps of 1989, 1999, and 2010, so that the classifier never used labels or imagery of the test years. We measured classification performance using macro-averaged F1 (macro-F1) and class-specific F1 scores. Training and evaluating classifiers in the target year provided a benchmark for interpreting transfer performance in relation to each input's ability to support land cover classification. Because most test pixels keep their class over the study period (92.4–98.1 %, depending on the test year), we also report transfer performance separately on the changed pixels, defined as the test pixels whose Level-1 class in the test-year reference map differs from that in the 2019 map (7.6 %, 3.3 %, and 1.9 % of the test pixels in 1989, 1999, and 2010). Of these, we used the pixels that are also interior pixels of the 2019 map (2.3 %, 1.4 %, and 0.8 % of the test pixels), so that the changed pixels lie away from class boundaries in both maps. To assess temporal generalization relative to other approaches, we repeated these evaluations with three baseline inputs (Section S2.2): time-series spectral metrics (Hansen et al., 2013), COLD features (Zhu et al., 2020), and the embedded seamless data (ESD; Chen et al., 2026), which are available from 2000 onwards and were therefore evaluated for 2010 only. Sampling, training, and scoring procedures are described in Section S2.3. To extend the comparison to other foundation models, we conducted short-term transfer experiments that included AlphaEarth Foundations (Brown et al., 2025), Temporal Embeddings of Surface Spectra for Earth Representation and Analysis (TESSERA; Feng et al., 2026), and ESD embeddings (Section S2.2), with results reported in the Supplement. We trained softmax regression classifiers on the 2023 Level-3 reference data and applied them unchanged to 2018, 2019, 2021, and 2022. The 41 Level-3 classes were grouped into the seven Level-1 classes (Table S2). These experiments followed the sampling and scoring procedures described in Section S2.3.

### *2.3.2 Evaluation of temporal consistency of the annual representation maps*

To evaluate the temporal consistency of the annual representation maps, we measured long-term representation stability and examined the sensitivity of the representations to sensor types, acquisition conditions, and data quality issues in the constituent Landsat images, including cloud cover and Landsat 7 scan-line corrector (SLC)-off gaps. Temporal consistency requires comparable representations of equivalent surface conditions across sensors, acquisition conditions, and observation years. The land cover mapping evaluation of Section 2.3.1 provided a downstream proxy for the temporal consistency of Landsat-LeJEPA representation maps, but land cover classifiers can tolerate representation differences that do not cross their decision boundaries. The scarcity of historical reference data also limited comparable evaluations for other downstream tasks. We therefore complemented the land cover mapping evaluation by assessing the temporal consistency of the representations directly, for Landsat-LeJEPA and for two baseline inputs, time-series spectral metrics and COLD features.

To see whether the representations maintained consistency under equivalent surface conditions across observation years, we measured long-term representation stability at pixels whose reference class did not change over the record. From the test pixels of Section 2.3.1 that belong to both the 1989 and 2019 test sets, we selected pixels assigned the same Level-1 class in all four reference maps (1989, 1999, 2010, and 2019) with a homogeneous $3 \times 3$ neighborhood in each map and with representations from all three inputs in both years, and randomly sampled up to 3,000 pixels per class, yielding 14,156 pixels. For each input, we standardized every dimension using the mean and standard deviation of the sampled pixels' 2019 representations. For each sampled pixel, we calculated three cosine similarities: between its 1989 and 2019 representations (same class, identical location), between its 2019 representation and that of a randomly selected other sampled pixel of the same class (same class, different location), and between its 2019 representation and that of a randomly selected other sampled pixel of any class (any class, different location). Cosine similarity measures the alignment of two feature vectors as the cosine of the angle between them, ranging from −1 for opposite directions to 1 for identical directions. The first comparison measures temporal stability at the same location. A higher similarity in the first comparison than in the second indicates that the representations retain distinctions among locations within the same land cover class. The third comparison provides a reference for similarity between randomly paired locations.

To assess representation consistency across sensor types and acquisition conditions of the constituent images, we used satellite and path identification tests as basic checks of sensitivity to these differences, and examined qualitatively whether cloud cover and SLC-off gaps in individual images were carried into the annual maps. The satellite test assessed whether the source satellite, such as Landsat 5 or 7, remained identifiable in annual maps generated separately from different satellites for the same location and year (Section 2.2). The path test assessed whether maps generated from constituent images from different orbital paths of the same satellite remained distinguishable for the same location and year. These images from adjacent orbital paths observe the same location from opposite viewing directions within the overlap of their swaths, allowing the comparison while holding the sensor type fixed (Section S2.4). Because the satellite- and path-specific image sets contain observations acquired on different dates, differences between the maps can also reflect variation in solar geometry and atmospheric conditions. Successful identification would indicate that information associated with the source satellite or orbital path remained accessible in the representations. We used 400 test locations within the overlap of adjacent paths and randomly selected 32 relative pixel positions once, sharing these positions across all locations, years, inputs, and conditions to limit near-duplicate samples with similar temporal context (Section S2.4). For each input, we fitted logistic regression, the two-class case of the softmax regression of Section S2.3, to standardized features with a fixed L2 penalty. We evaluated the classifiers by five-fold spatial block cross-validation with the $50 \times 50 \text{ km}$ blocks and folds (Section S2.3, Section S2.4) and measured identification by the area under the receiver operating characteristic curve (AUC) of the held-out predictions, reported as the mean and standard deviation over the five folds (Section S2.3). AUC values closer to 0.5 indicate weaker discrimination between satellites or paths. For the qualitative check of robustness to cloud cover and SLC-off gaps, we compared the annual maps generated from Landsat 7 images only, from Landsat 8 images only, and from both satellites, together with the representations of the individual images, to see whether the SLC-off gaps and cloud patterns visible in individual images persisted in the annual maps.

# 3. Results

## *3.1 Transfer performance of land cover classifiers over three decades*

Landsat-LeJEPA showed the smallest loss of accuracy when classifiers trained using the 2019 Level-1 reference data were applied unchanged to earlier years (Figure 2 and Table 1). For pixels whose land cover did not change (Figure 2a), transfer changed the macro-F1 of Landsat-LeJEPA by +0.3, +3.5, and −0.9 percentage points in 2010, 1999, and 1989, whereas it changed the macro-F1 of COLD features by −3.1, −6.5, and −13.5 points, that of time-series spectral metrics by −5.2, −14.2, and −23.0 points, and that of ESD by −4.6 points in 2010. For pixels whose land cover changed (Figure 2b), transfer changed the macro-F1 of Landsat-LeJEPA by −3.1 and −3.7 points in 1999 and 1989, compared with −6.1 and −8.0 points for COLD features and −8.2 and −9.6 points for time-series spectral metrics. In 2010, transfer changed the macro-F1 on changed pixels by −3.1 to −1.3 points for all inputs, with a slightly larger decrease for Landsat-LeJEPA (−3.1 points) than for the other inputs (−2.6 to −1.3 points). In the per-class results for 1989, Landsat-LeJEPA decreased least or increased most in every class, with changes in class-specific F1 of −9.7 to +5.3 points, compared with −45.8 to −0.1 points for COLD features and −53.9 to −1.8 points for time-series spectral metrics (Table 1). The largest per-class decrease occurred for wetland with all three inputs. In the per-class results for ESD, evaluated in 2010, class-specific F1 changed by −15.1 to +1.1 points, with the largest decrease also for wetland.

After transfer, Landsat-LeJEPA achieved the highest macro-F1 of all inputs in every test year (Figure 2). On pixels whose land cover did not change, Landsat-LeJEPA without transfer scored 4.2 points higher than COLD features in 2019 but 0.6, 5.2, and 4.0 points lower in 2010, 1999, and 1989. After transfer, Landsat-LeJEPA scored higher than COLD features by 2.8, 4.8, and 8.5 points in 2010, 1999, and 1989, higher than time-series spectral metrics by 12.5, 20.1, and 22.9 points, and higher than ESD by 6.5 points in 2010. On pixels whose land cover changed, Landsat-LeJEPA also scored the highest after transfer, exceeding COLD features by 0.4, 5.4, and 9.7 points in 2010, 1999, and 1989, time-series spectral metrics by 6.7, 8.6, and 8.1 points, and ESD by 2.3 points in 2010. The per-class results for 1989 showed the same shift: COLD features had the highest F1 in five of the seven classes without transfer, whereas Landsat-LeJEPA had the highest F1 in five classes after transfer (Table 1).

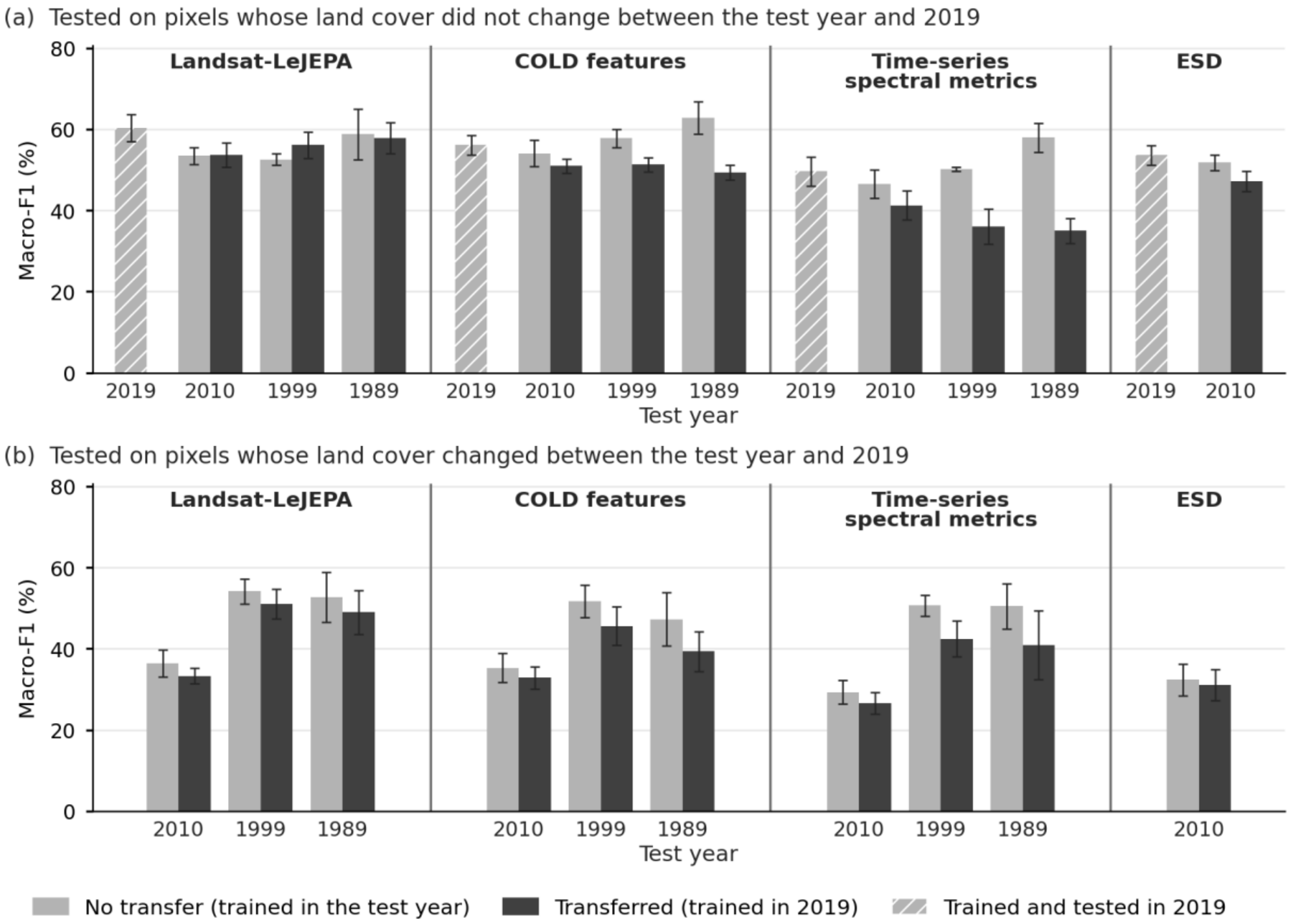

**Figure 2** Long-term temporal generalization of land cover classification. Classifiers trained using the 2019 Level-1 labels were transferred unchanged to 2010, 1999, and 1989 (dark bars) and compared with classifiers trained using the labels of each test year (light bars). Hatched bars show classifiers trained and tested in 2019. (a) Macro-

F1 on test pixels assigned the same class in the test-year and 2019 reference maps. (b) Macro-F1 on test pixels assigned different classes in the test-year and 2019 reference maps. All classifiers are softmax regression. Error bars show ±1 standard deviation across the five spatial folds. ESD embeddings are available only from 2000 onward and therefore appear only for 2019 and 2010.

**Table 1** Land cover classification performance in 1989 without and with long-term transfer. Softmax regression classifiers were trained using the 1989 or 2019 Level-1 reference data and evaluated on the same test pixels of the 1989 Level-1 reference map. No transfer denotes classifiers trained using the 1989 reference data, Transferred denotes classifiers trained using the 2019 reference data, and Difference is Transferred minus No transfer. Because ESD embeddings are available only from 2000 onward, ESD was instead trained using the 2010 or 2019 Level-1 reference data and evaluated on the test pixels of the 2010 Level-1 reference map, so its differences span a shorter interval than those of the other inputs. Values are class-specific F1 scores and macro-F1, the mean of the seven class-specific F1 scores, in % ± standard deviation over the five spatial folds; differences are means ± standard deviations of the paired fold differences. The test pixels include pixels whose land cover changed, so macro-F1 differs from the values in Figure 2a. Bold marks, for each class and for macro-F1, the input whose F1 score decreased least or increased most after transfer, among the inputs evaluated in 1989.

| Class | | Landsat-LeJEPA | COLD features | Time-series spectral metrics | ESD |
| --- | --- | --- | --- | --- | --- |
| Built-up land | No transfer | 72.9±14.8 | 79.5±6.8 | 73.2±7.6 | 65.8±6.2 |
| | Transferred | 70.1±10.0 | 54.1±15.8 | 45.9±16.0 | 61.2±8.6 |
| | Difference | **-2.8±7.2** | -25.5±12.2 | -27.3±14.7 | -4.6±2.6 |
| Agricultural land | No transfer | 81.5±6.5 | 85.1±5.5 | 83.4±4.3 | 75.9±5.3 |
| | Transferred | 86.5±4.4 | 78.8±4.2 | 71.6±6.5 | 70.1±6.0 |
| | Difference | **+5.0±5.0** | -6.3±2.7 | -11.8±5.2 | -5.8±2.5 |
| Forest | No transfer | 92.4±3.0 | 97.6±0.9 | 92.9±1.6 | 96.1±0.3 |
| | Transferred | 95.8±1.1 | 97.4±0.6 | 78.4±5.0 | 95.0±0.4 |
| | Difference | **+3.5±2.5** | -0.1±1.2 | -14.5±5.9 | -1.1±0.7 |
| Grassland | No transfer | 6.6±8.3 | 9.6±10.7 | 4.2±4.9 | 5.2±3.4 |
| | Transferred | 12.0±12.3 | 5.3±4.4 | 2.4±3.2 | 6.0±4.5 |
| | Difference | **+5.3±5.6** | -4.4±7.4 | -1.8±1.7 | +0.8±1.5 |
| Wetland | No transfer | 63.9±10.0 | 60.3±15.9 | 60.3±12.8 | 21.7±7.2 |
| | Transferred | 54.2±10.6 | 14.5±6.7 | 6.4±5.5 | 6.6±2.0 |
| | Difference | **-9.7±12.1** | -45.8±13.3 | -53.9±12.3 | -15.1±6.2 |
| Barren land | No transfer | 21.9±13.1 | 32.8±15.0 | 44.4±14.2 | 18.2±5.1 |
| | Transferred | 17.3±7.6 | 24.5±13.0 | 18.7±7.4 | 19.3±6.9 |
| | Difference | **-4.6±8.6** | -8.3±4.5 | -25.7±9.7 | +1.1±2.3 |
| Water | No transfer | 82.0±8.7 | 84.7±5.3 | 76.9±7.6 | 83.4±4.5 |
| | Transferred | 80.1±4.9 | 73.3±5.2 | 34.8±10.4 | 73.6±6.2 |
| | Difference | **-1.9±6.0** | -11.4±6.4 | -42.1±17.2 | -9.9±7.8 |
| Macro-F1 | No transfer | 60.2±6.1 | 64.2±4.1 | 62.2±4.2 | 52.3±1.3 |
| | Transferred | 59.4±3.7 | 49.7±2.9 | 36.9±3.3 | 47.4±2.2 |
| | Difference | **-0.7±3.7** | -14.5±2.9 | -25.3±4.6 | −4.9±1.8 |

### *3.2 Representation stability over three decades*

Landsat-LeJEPA representations of pixels whose land cover reference class did not change over the record remained close to themselves across three decades while staying distinct from other pixels of the same class (Figure 3). For Landsat-LeJEPA representations, the median cosine similarity for the same class at an identical location between 1989 and 2019 was 0.866. Within 2019, the median similarity was 0.297 for the same class at different locations and −0.046 for any class at different locations. COLD features showed higher similarity for the same class at an identical location (0.983), but similarity was also high for the same class at different locations (0.607). The difference between these two same-class comparisons was therefore 0.38 for COLD features, compared with 0.57 for Landsat-LeJEPA. Time-series spectral metrics showed a small difference between the same class at an identical location (0.852) and the same class at different locations (0.771). Similarities for any class at different locations had the widest spread, with a median of −0.004. For all three inputs, the median similarity for any class at different locations was close to zero, whereas the extent to which similarity at an identical location exceeded similarity at different locations within the same class varied substantially among the inputs.

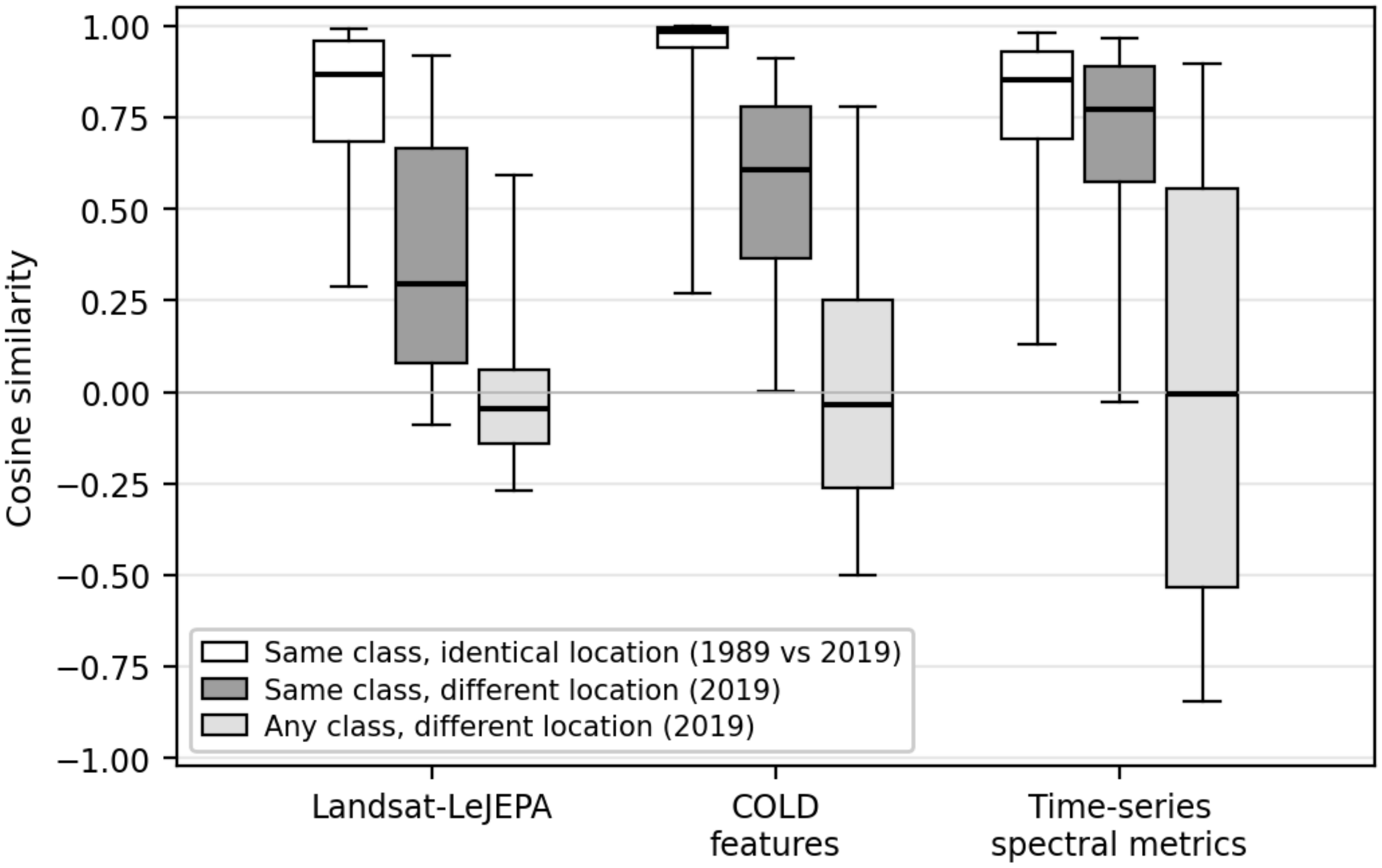

**Figure 3** Cosine similarity between the Landsat-LeJEPA representations, COLD features and time-series spectral metrics of pixels whose Level-1 class was the same in the 1989, 1999, 2010 and 2019 reference maps. Each dimension was standardized with the mean and standard deviation of the sampled pixels' 2019 values. For each sampled pixel, the three boxes show the cosine similarity between its 1989 and 2019 representations (same class, identical location), between its 2019 representation and that of a randomly selected other sampled pixel of the same class (same class, different location), and between its 2019 representation and that of a randomly selected other sampled pixel of any class (any class, different location). Boxes show the median and interquartile range. Whiskers show the 5th and 95th percentiles.

Landsat-LeJEPA produced closely corresponding representation maps from constituent images acquired by different satellites and retained little information from which a linear classifier could identify the source satellite. In the satellite test, maps generated separately from Landsat 5 and Landsat 7 images in 2001, and from Landsat 7 and Landsat 8 in 2018, showed the same spatial patterns, with median pixel-wise cosine similarities of 0.994 for both pairs (Figure 4a, b). The corresponding COLD feature maps had median similarities of 0.619 and 0.559 and the time-series spectral metric maps 0.674 and 0.469, with visible differences in color. Moreover, linear classifiers distinguished the source satellites from Landsat-LeJEPA representations only slightly better than random guessing, with AUCs of 0.505 ± 0.000 for Landsat 5 versus 7 and 0.511 ± 0.002 for Landsat 7 versus 8 (Table 2). The source satellite was readily identifiable from COLD feature maps and time-series spectral metric maps, with AUCs of 0.980 and 0.998 for COLD features and 0.819 and 0.965 for time-series spectral metrics.

Landsat-LeJEPA representation maps generated from constituent images acquired along different orbital paths of the same satellite showed closely corresponding spatial patterns, and linear classifiers had difficulty identifying the source orbital path. The representation maps generated separately from constituent images of different orbital paths had a median pixel-wise cosine similarity of 0.979 for Landsat 5 in 2003 and 0.980 for Landsat 7 in 2012 (Figure 4c, d). The corresponding path-specific COLD feature maps had median similarities of 0.575 and 0.644, and the time-series spectral metric maps had median similarities of 0.368 and 0.117. Furthermore, the source orbital path of the constituent images was only weakly distinguishable from Landsat-LeJEPA representations, with AUCs of 0.522 ± 0.004, 0.519 ± 0.001, and 0.525 ± 0.003 for Landsat 5, 7, and 8, respectively (Table 2). Both baseline inputs allowed clearer discrimination between paths, with AUCs of 0.799–0.906 for COLD features and 0.664–0.746 for time-series spectral metrics.

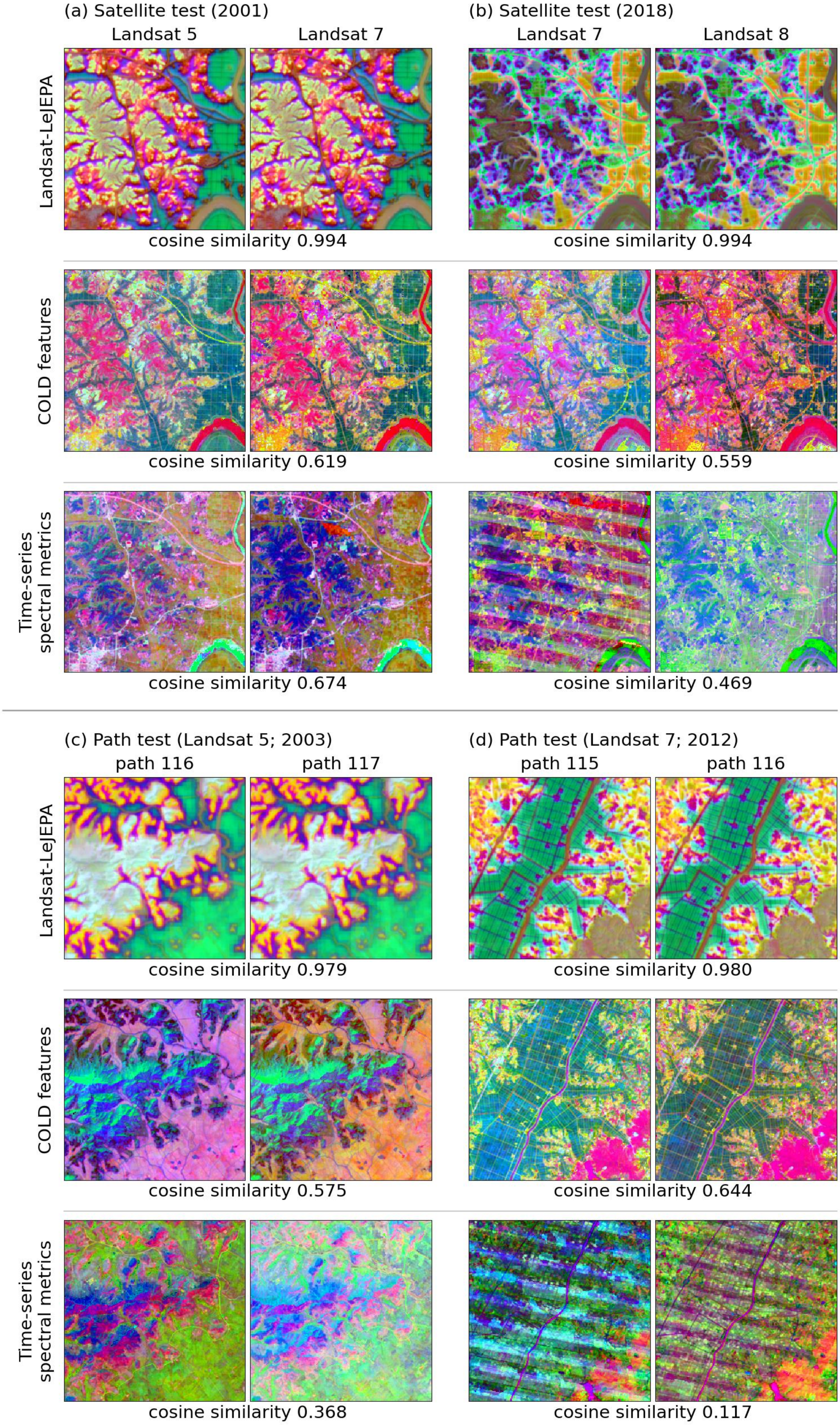

(a) Satellite test (2001)
Landsat 5
Landsat 7
(b) Satellite test (2018)
Landsat 7
Landsat 8
Landsat-LeJEPA
cosine similarity 0.994
cosine similarity 0.994
COLD features
cosine similarity 0.619
cosine similarity 0.559
Time-series spectral metrics
cosine similarity 0.674
cosine similarity 0.469
(c) Path test (Landsat 5; 2003)
path 116
path 117
(d) Path test (Landsat 7; 2012)
path 115
path 116
Landsat-LeJEPA
cosine similarity 0.979
cosine similarity 0.980
COLD features
cosine similarity 0.575
cosine similarity 0.644
Time-series spectral metrics
cosine similarity 0.368
cosine similarity 0.117

**Figure 4** Annual maps of the same location and year produced from different satellites (a, b) or from different orbital paths of the same satellite (c, d), for Landsat-LeJEPA representations, COLD features and time-series spectral metrics. Each map was generated using only the images from the satellite or path identified above its panel: (a) Landsat 5 versus Landsat 7 in 2001, (b) Landsat 7 versus Landsat 8 in 2018, (c) Landsat 5 path 116 versus path 117 in 2003, and (d) Landsat 7 path 115 versus path 116 in 2012, during the scan-line corrector failure of Landsat 7. Colors show the first three principal components of each input, fitted to the two maps of a pair jointly with the same projection and color scaling. Colors are comparable within a pair but not across pairs or rows. The number below each pair is the median over pixels of the cosine similarity between the two maps after standardizing each dimension within the pair. Because the two image sets of a pair were acquired on different dates, differences between the two maps also reflect differences in acquisition dates and conditions of the constituent images.

**Table 2** Identification of the source satellite and orbital path from each input. Values are reported as the area under the receiver operating characteristic (ROC) curve (AUC) ± standard deviation over the five spatial folds. An AUC of 0.5 indicates that the classifier could not distinguish the two satellites or paths better than random guessing, whereas an AUC of 1 indicates perfect discrimination. Higher values indicate that the source satellite or orbital path was more readily identifiable from the input. Satellite tests compare Landsat 5 with 7 (1999-2011) and Landsat 7 with 8 (2013-2023). Path tests compare the eastern and western paths of the same satellite (Landsat 5, 1984-2011; Landsat 7, 1999-2023; Landsat 8, 2013-2023). The lowest AUC in each comparison is shown in bold.

| | **Satellite test** | | **Path test** | | |
| --- | --- | --- | --- | --- | --- |
| | **Landsat 5 vs. 7** | **Landsat 7 vs. 8** | **Landsat 5** | **Landsat 7** | **Landsat 8** |
| **Linear classifier** | | | | | |
| Landsat-LeJEPA | **0.505±0.000** | **0.511±0.002** | **0.522±0.004** | **0.519±0.001** | **0.525±0.003** |
| COLD features | 0.980±0.009 | 0.998±0.001 | 0.906±0.015 | 0.799±0.032 | 0.804±0.019 |
| Time-series spectral metrics | 0.819±0.013 | 0.965±0.002 | 0.746±0.010 | 0.664±0.009 | 0.690±0.006 |

Annual representation maps remained robust to clouds and repeated SLC-off gaps in the input images. The Landsat 7 sequence contained SLC-off gaps throughout the year, whereas the Landsat 8 sequence included several cloud-affected images. SLC-off gaps and cloud patterns remained visible in the corresponding representations of constituent images (Figure 5a, b), but were barely visible after annual summarization. The annual representation maps generated from Landsat 7 images, Landsat 8 images, and images selected from both satellites showed highly similar spatial patterns (Figure 5c-e). The median pixel-wise cosine similarity between the maps generated from Landsat 7 and Landsat 8 was 0.991. The map generated from images selected from both satellites had median cosine similarities of 0.995 with the map generated from Landsat 7 and 0.997 with the map generated from Landsat 8.

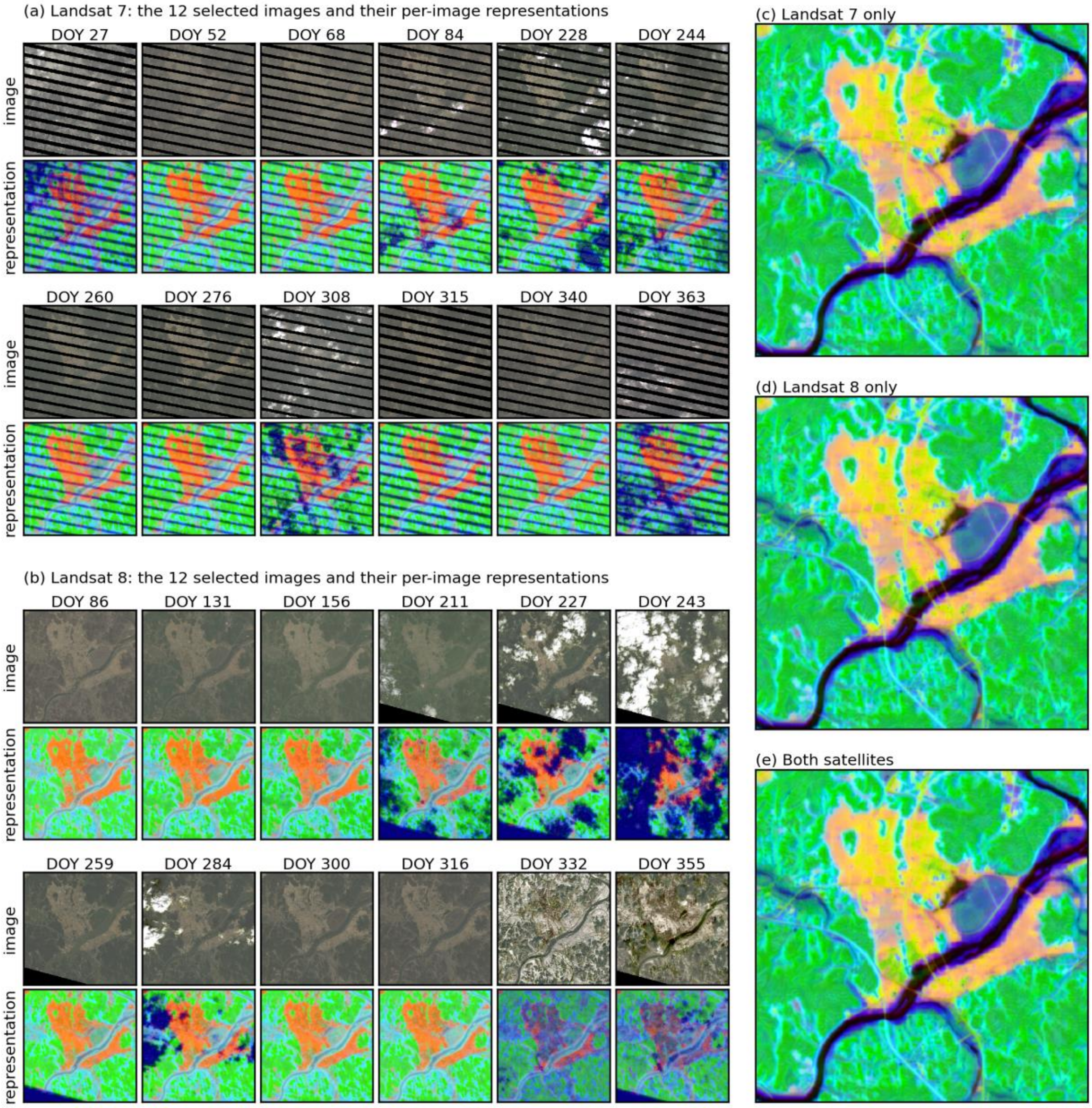

**Figure 5** Robustness of annual representation maps to cloud cover and Landsat 7 SLC-off gaps. All panels show the same area in 2013. (a, b) The 12 selected Landsat 7 and Landsat 8 images, respectively, shown in true color with their corresponding encoder-produced pixel-level representations below. Acquisition dates are labeled by day of year (DOY). (c-e) Annual representation maps generated from images selected from Landsat 7 only, Landsat 8 only, and both satellites, respectively. Representation colors show the first three principal components, using one shared projection for (a, b) and a separate shared projection for (c-e).

# 4. Discussion

## *4.1 Temporal generalization with Landsat-LeJEPA*

Temporal generalization of a mapping model $y = f(x)$ requires two conditions: the input $x$ keeps the same meaning across years, and the mapping f stays the same. Differences in sensor spectral response and image processing can change surface reflectance under the same surface conditions (Holden and Woodcock, 2016; Roy et al., 2016a). Despite extensive efforts to make Landsat inputs comparable across sensors, through reflectance harmonization, design of metrics, and time-series modeling (Crawford et al., 2023; Hansen et al., 2013; Roy et al., 2016b; Zhu et al., 2020), cross-sensor differences persist (Jensen et al., 2026), and models transferred across periods can still be biased (Filippelli et al., 2024). Temporal generalization therefore still leaves room for improvement. Landsat-LeJEPA addresses the first condition by learning representations shared across sensors and acquisitions. We first discuss the temporal consistency of the Landsat-LeJEPA representations in terms of their stability across decades (Figure 3), sensitivity to sensor and acquisition differences (Figure 4, Table 2), and robustness to cloud cover and SLC-off gaps (Figure 5). We then use land cover mapping as a downstream example to discuss whether the consistent representations led to temporal generalization (Figure 2, Table 1) and what the remaining loss indicates about the mapping $f$.

Landsat-LeJEPA can help make inputs more comparable across mapping periods while retaining information useful for downstream prediction. For pixels whose land cover did not change, Landsat-LeJEPA representations of the same class at an identical location remained similar over three decades and across three Landsat sensor generations, while representations of the same class at different locations remained distinct (Figure 3). COLD features were similar for the same class at an identical location and differed less than Landsat-LeJEPA representations across locations within the same class, so less within-class detail may be available to carry across decades (Figure 3). For time-series spectral metrics, the similarity for the same class at an identical location was close to the similarity for the same class at different locations, making temporal changes harder to distinguish from differences between locations (Figure 3). Because some mapping targets can vary within a land cover class (Choi et al., 2026; Lee et al., 2025; Su et al., 2026; Wang et al., 2026), temporally consistent representations that also keep the same class at different locations distinct could support mapping tasks beyond land cover classification. Moreover, the source satellite and orbital path were harder to identify from Landsat-LeJEPA representations than from COLD features or time-series spectral metrics (Figure 4, Table 2). A Landsat-LeJEPA-based mapping model trained in one sensor era may therefore have fewer sensor-specific cues to rely on, and a mapping model fitted in the Landsat 8 era is less likely to depend on features that disappear in the Landsat 5 era. With COLD features and time-series spectral metrics, sensor-specific differences remained identifiable (Table 2), so a mapping model trained in one sensor era can learn associations that hold for only one sensor. Furthermore, clouds and SLC-off gaps present in the constituent images did not carry into the annual representation maps (Figure 5), which may reduce temporal inconsistencies arising from differences in observation quality across Landsat sensor generations.

Temporally consistent representations enabled temporal generalization of a downstream land cover classifier across decades. A classifier trained on 2019 reference data can lose accuracy in an earlier year for two reasons. First, the input for the same land surface can differ between 2019 and the earlier year. Second, the reference map of the earlier year can assign a different class than the 2019 map to the same land surface. In our land cover mapping experiment, all inputs were evaluated against the same reference maps, test pixels and classifier, so the second reason affected all inputs alike. The differences among inputs in the change of accuracy after transfer therefore come from the first reason, that is, from how much each input changed for the same land surface (Figure 2, Table 1). With Landsat-LeJEPA as input, the classifier trained on 2019 reference data lost the least accuracy among the inputs when applied to 2010, 1999 and 1989, and the advantage over the other inputs on pixels whose land cover did not change grew with the interval between the training and test years (Figure 2, Table 1). Earlier studies transferred Landsat classifiers across years under restrictive conditions, such as legends of one or two forest classes and intervals of a few years (Pax-Lenney et al., 2001; Woodcock et al., 2001), or adapted the classifier to each period with pixels that stayed stable over time (Huang et al., 2020; Zhang et al., 2024). With temporally consistent inputs, one classifier for a seven-class legend was transferred over three decades and three Landsat sensor generations without such conditions or adaptation.

Even with temporally consistent inputs, changes in the mapping $f$ still limited temporal generalization, but the consistent inputs revealed changes in $f$. In land cover classification, $x$ denotes the input features at a pixel, and $f$ represents the relationship between these features and the reference land cover class. With consistent $x$, a loss in accuracy after temporal transfer has two sources related to $f$. First, $f$ itself can differ between years when the reference maps of different years assign different labels to the same land surface. The short-term temporal generalization experiment (Section S3.1) shows the first source most clearly. Over one to five years, the inputs and the land surface of pixels whose land cover did not change can be expected to change little, yet Landsat-LeJEPA lost more accuracy on pixels whose land cover did not change within five years than over three decades in the long-term experiment (Figure S4a, Figure 2a). The Level-3 maps of different years were produced from different source imagery and in different formats (Table S1), so the maps of different years likely draw class boundaries differently, and a classifier trained on the map of one year learns class boundaries that differ from the class boundaries of the map of another year. Second, the recent reference data may not cover the inputs of earlier years, so the inputs of the target year can fall outside the domain of $f$, the range of inputs covered by the training data. Inconsistent inputs widen the gap, because the same land surface moves to a different input when the sensor changes. Consistent inputs remove the part of the gap caused by sensors, but not the part caused by changes in the land surface itself. For example, about 28 % of the tidal flats of the Yellow Sea present in the 1980s were lost to reclamation by the late 2000s (Murray et al., 2014), so a classifier trained on 2019 data must label tidal flats of 1989 that the classifier rarely saw. Wetland, the class that lost the most accuracy with every input (Table 1), is likely affected by the two sources together. The labels of tidal flats depend on the water level and tide at the time of the source images, so the same flat can be mapped as wetland in the map of one year and as water in the map of another year (Dronova, 2015; Gallant, 2015), and reclamation reduced the tidal flats available for training in 2019. The two sources cannot be separated without reference samples interpreted under one protocol across periods (Olofsson et al., 2014). Nevertheless, consistent inputs could show where the second source applies without reference samples. Because consistent inputs give the same land surface the same representation regardless of the sensor, an earlier representation far from all training representations indicates a land surface missing from the training data rather than a change of sensor. The distance from an earlier representation to the nearest training representations could therefore map where a classifier trained on 2019 data is applied outside the domain of $f$, as proposed for estimating the area of applicability of spatial prediction models (Meyer and Pebesma, 2021).

## *4.2 Historical mapping as another use of Earth observation foundation models*

Historical mapping offers a complementary use of Earth observation foundation models. Self-supervised pretraining in Earth observation has commonly been used to learn representations that can be reused across multiple downstream tasks (Brown et al., 2025; Feng et al., 2026; Lacoste et al., 2023; Marsocci et al., 2025; Stewart et al., 2023). In contrast to the emphasis on generalization across tasks, we used self-supervised pretraining in Landsat-LeJEPA to improve long-term temporal generalization for a single mapping task, so that a mapping model trained on contemporary reference data can be applied to past decades. Recent studies have evaluated the temporal generalization of existing Earth observation foundation models across seasons and years. Doerksen and Kerner (2026) benchmarked existing foundation models on agricultural field segmentation by training on Sentinel-2 images from one acquisition window of the growing season or from 2018 and testing on another window or on 2019, and Ball et al. (2026) applied tree species classifiers trained on 2018 embeddings from AlphaEarth Foundations and TESSERA to the corresponding 2019 embeddings. Mughees et al. (2026) evaluated the temporal transferability of cropland classifiers using annual AlphaEarth Foundations embeddings from 2018 to 2023. Our results extend such tests to three decades and three Landsat sensor generations, where differences between sensors add to differences between years. In our experiments, AlphaEarth Foundations and TESSERA more accurately classified pixels whose land cover did not change than Landsat-LeJEPA without transfer, but lost more accuracy after transfer over one to five years in most test years (Section S3.1). ESD also lost more accuracy than Landsat-LeJEPA on pixels whose land cover did not change in three of the four short-term test years and after transfer from 2019 to 2010 (Section S3.1, Figure 2a). The smaller loss of accuracy after transfer matched the goal of pretraining Landsat-LeJEPA for temporal generalization rather than for use across many tasks. We expect foundation model techniques to be used more widely for historical mapping from multi-decadal archives that combine observations from different sensors.

### *4.3 Evaluating historical maps without historical reference data*

Evaluating historical maps of other surface variables will require approaches that account for the scarcity of reference data from the target period. A model trained on contemporary reference data can be applied to earlier Landsat imagery, but direct measurements missing from the historical record cannot be collected retrospectively (Filippelli et al., 2024). Where direct evaluation is limited, one approach is to test whether the maps reproduce patterns expected from known processes and documented independently of the data used to fit the model (Gallagher et al., 2021; Grimm and Railsback, 2012). For example, independently documented stand-replacing harvests could be used to test whether predicted forest biomass declines at the recorded locations and times. Agreement with several independent lines of evidence would support inferences about the timing, location, and direction of change at the scales tested. Estimating error in absolute historical biomass would still require suitable quantitative reference data. Developing such evaluations would help establish which inferences about past surface conditions Landsat-LeJEPA can support when models trained on contemporary reference data are applied to other variables with sparse historical observations.

## 5. Conclusion

Landsat-LeJEPA offers a practical route to historical mapping by making input consistency an explicit objective of self-supervised pretraining. Repeated observations of the same area and period provide the basis for learning comparable inputs across sensors and acquisition conditions, shifting the alignment of the Landsat archive from surface reflectance to a learned representation space. Landsat-LeJEPA enables a mapping relationship learned from contemporary reference data to remain useful across decades. Historical mapping therefore offers a complementary use of Earth observation foundation model techniques, with temporal generalization within a mapping task complementing the more common emphasis on generalization across tasks. Broader application will require computational infrastructure for processing the global archive and credible evaluation of historical predictions where reference data are scarce. Within these constraints, Landsat-LeJEPA provides a foundation for connecting the growing availability of contemporary reference data with the long observational record needed to investigate past land surface conditions.

# Data availability

Landsat-LeJEPA annual representation maps for 1984-2023 generated in this study will be made publicly available when this article is published. The official implementation of Landsat-LeJEPA is available at https://github.com/Tackang/Landsat-LeJEPA

# Declaration of competing interest

The authors declare that they have no known competing financial interests or personal relationships that could have appeared to influence the work reported in this paper.

# Acknowledgments

This study was supported by the Technology Development Project for Creation and Management of Ecosystem based Carbon Sinks (202300218237) through the Korea Environmental Industry & Technology Institute (KEITI) funded by the Ministry of Climate, Energy and Environment, and the National Research Foundation of Korea (RS-2024-00348585).

# Declaration of generative AI and AI-assisted technologies in the manuscript preparation process

During the preparation of this work, the authors used ChatGPT and Claude for proofreading and code development. After using these tools, the authors reviewed and edited the content as needed and take full responsibility for the content of the published article.

# Supplementary material

# S1. Implementation details for Landsat-LeJEPA (Section 2.1)

## *S1.1 Training data curation and augmentation*

***Landsat data*.** We used Landsat 4/5, 7, and 8/9 Collection 2 Level-2 Tier-1 surface reflectance images of the Korean Peninsula and Jeju Island acquired from 1984 to 2023. Six spectral bands (blue, green, red, near-infrared, shortwave infrared 1 and 2) and the quality assessment band were used. Landsat 4 images (1988–1992) were grouped with Landsat 5 images because both carry the Thematic Mapper sensor, and Landsat 9 images were grouped with Landsat 8 images because of the similar designs of the OLI and OLI-2 sensors. Each spectral band was standardized with its mean and standard deviation measured over the archive. Pixels flagged as clear, water or snow in the quality assessment band and with no fill or saturated values in the six spectral bands were treated as valid observations. This validity mask was not given to the encoder and was used only to choose the pixels on which the constituent-prediction loss was evaluated (Eq. 9).

***Training dataset***. Training of Landsat-LeJEPA requires a pair of Landsat image sequences as one training sample. We first divided the Landsat data spatially into 955,897 images of $16 \times 16$ pixels ($480 \text{ m} \times 480 \text{ m}$) (Figure S1). Only images with at least half of the image pixels flagged as clear were retained. Each training sample consisted of a pair of image sequences from one image over a one-year period. When two Landsat sensors were operating, we randomly selected 12 images from each sensor within the window and constructed one sequence per sensor ($T = 12$; Section 2.1). When only one sensor was operating, both sequences were constructed from that sensor’s images without sharing an image. Because a one-year window often contained fewer than the 24 images needed for two sequences of length 12, we used shorter sequences during these periods. We randomly sampled $2T$ images within the window and randomly divided them into two sequences of length $T$, with $T$ selected for each batch as described below. For both single- and two-sensor periods, images were selected from distinct acquisition dates and ordered by acquisition time within each sequence.

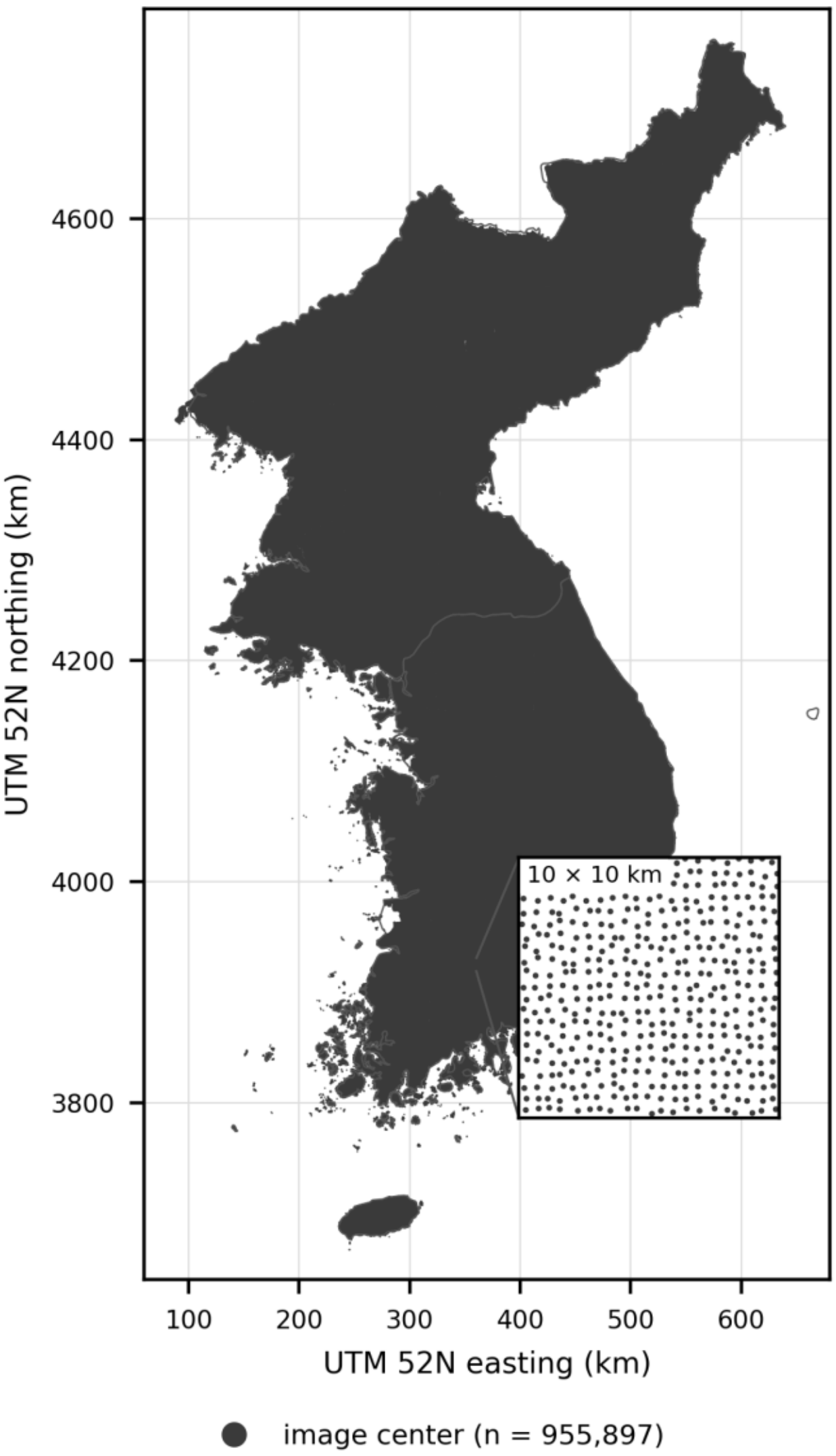

**Figure S1** Centers of the 955,897 images of the training archive.

Training proceeded by steps rather than epochs, with each step processing one training batch. At each step, we first selected one of four sensor eras with probability proportional to its duration: Landsat 4/5 only (March 1984 to July 1999; 0.386), Landsat 5 and 7 (July 1999 to November 2011; 0.312), Landsat 7 only (November 2011 to March 2013; 0.035), or Landsat 7 and 8/9 (April 2013 to November 2023; 0.267). For single-sensor eras, we also randomly selected $T$ from 2, 3, 4 or 6. For each sample, we randomly selected an image and a one-year window within the selected era, requiring that the window contain enough images to construct both sequences. The numbers of images with at least one such window were 954,969, 617,761, 935,722 and 828,716 for the four eras, respectively. Samples were drawn independently at each step, allowing an image to recur with different windows and image selections.

***Dataset augmentation.*** We applied three types of data augmentation to the training samples: sequence length, spatial crop, and sub-period augmentation. First, sequence length augmentation exposed the model to shorter sequences during the two-sensor eras. With a probability of 0.5 per batch, a sequence length between 4 and 11 was drawn for the batch, and both sequences of every sample were shortened to that length by randomly selecting images from each sequence. The selected images retained their acquisition order. Second, spatial crop augmentation provided different spatial views of the same image. We independently sampled a random resized crop for each sequence, with an area fraction of 0.3 - 1.0 and an aspect ratio of 3/4 - 4/3, and applied a horizontal flip with a probability of 0.5. The same transformation was applied to all images within a sequence, and each crop was resized to $16 \times 16$ pixels. Because the two crops could cover different parts of the image, we resampled one map onto the pixel grid of the other and evaluated the summarized representation map loss and the constituent-prediction loss only within their spatial overlap (Eq. 7, Eq. 9). Third, sub-period augmentation allowed the summarizer to learn from different periods within a year. For each sequence independently, we selected a consecutive subset of images as input to the summarizer. With a probability of 0.25, all images were selected. Otherwise, we uniformly sampled the number of images from two to the full sequence length and then uniformly sampled a valid starting position. Images outside the selected subset were masked out of the summarizer. For constituent prediction (Eq. 8), target images were selected from the other sequence only if they were acquired within the period covered by the source map. Because the subsets were selected independently, the summarized representation map loss could compare maps summarizing different sub-periods of the same year.

### *S1.2 Encoder*

The encoder of Landsat-LeJEPA was a Vision Transformer (ViT) trained from scratch (Dosovitskiy et al., 2021). We used ViT-Base with an embedding dimension of 768, 12 Transformer layers and 12 attention heads. The six spectral bands served as input channels. Because our mapping tasks operate at the Landsat pixel level, we used a ViT patch size of $1 \times 1$ pixel to retain a separate token for each pixel, rather than combine multiple pixels into a single token. Each $16 \times 16$ pixel input image therefore yielded 256 pixel tokens and one class token.

Following the use of a projection head after the output class token of ViT in LeWorldModel (Maes et al., 2026), we obtained the image-level representation in Eq. 3 by applying a projection head to the output class token. Our projection head was a two-layer multilayer perceptron (MLP; $768 \rightarrow 2048 \rightarrow 768$) with batch normalization and a Gaussian error linear unit (GELU) activation. The pixel-level representations were the output pixel tokens, without an additional projection head.

### *S1.3 Sequence and constituent predictors*

We adapted the action-conditioned causal Transformer of LeWorldModel (Maes et al., 2026) for intra- and cross-sequence prediction, using temporal information in place of actions. The sequence predictor ($predictor_{seq}$; Eq. 4) had six layers, 16 attention heads of width 64, a feed-forward width of 2048, a dropout rate of 0.1 and learned positional embeddings for up to 12 sequence positions. The Bcausal mask allowed each position to attend only to the current and preceding image-level representations. Predictor outputs were passed through a projection head with the same architecture as the encoder’s projection head (S1.2), but separate parameters, to obtain the predicted image-level representations (Eq. 5).

The constituent predictor ($predictor_{const}$; Eq. 8) received a 128-dimensional summarized representation at each pixel and predicted the corresponding 768-dimensional pixel-level representation of a target image. It consisted of a two-layer MLP ($128 \rightarrow 512 \rightarrow 128$) with GELU activation, followed by a linear output layer mapping 128 to 768 dimensions. The same network was applied independently at every pixel, without mixing information across spatial locations.

The sequence predictor received two quantities as temporal information: the time interval ($\Delta t$) between the source and target images and the target image’s calendar time ($\varphi$). Because Landsat images are irregularly spaced, sequence positions alone do not specify the elapsed time between observations. The constituent predictor received only the target image’s calendar time because its input summarized observations over a period rather than ending at a particular source image. We encoded calendar time as 12 sinusoidal components, $\sin(\frac{2\pi\varphi}{p_k})$ and $\cos(\frac{2\pi\varphi}{p_k})$, using six periods $p_k$ of 4, 2, 1, 1/2, 1/4, and 1/8 years. We standardized the time interval as $(\Delta t - 0.0773)/0.0664$, where $\Delta t$ was expressed in years. The mean of 0.0773 years and standard deviation of 0.0664 years were calculated from time intervals drawn with the training sampler. These values were fixed throughout training.

We converted the encoded temporal information into a temporal embedding using a network based on the action embedder architecture of LeWorldModel (Maes et al., 2026). A $1 \times 1$ convolution mapped the input to 10 channels, followed by a two-layer MLP with sigmoid linear unit (SiLU) activation. For the sequence predictor, the input comprised the 12 sinusoidal calendar time components and the standardized time interval, and the MLP had dimensions $10 \rightarrow 3072 \rightarrow 768$. For the constituent predictor, the input comprised only the sinusoidal calendar time, and the MLP had dimensions $10 \rightarrow 512 \rightarrow 128$. The resulting temporal embeddings conditioned both predictors through adaptive layer normalization with zero initialization (AdaLN-Zero; (Peebles and Xie, 2023). We applied AdaLN-Zero in every Transformer block of the sequence predictor and in a single residual block of the constituent predictor.

For constituent prediction, the source sequence’s summarized representation map was resampled onto the target image’s random resized crop grid (Section S1.1). When calculating $L_{const}$ (Eq. 9), we treated the target pixel-level representations as fixed values by detaching them from the computational graph. The loss updated the constituent predictor, the summarizer and the encoder through the source sequence.

### *S1.4 Summarizer*

The summarizer (Eq. 6) processed each sequence in Landsat-LeJEPA separately during training. For each pixel location, it received one 768-dimensional pixel-level representation from each image in the sequence and combined these representations into one 128-dimensional summarized representation. Repeating this operation independently at every pixel produced the summarized representation map. The summarizer consisted of two stages: self-attention across images, followed by cross-attention pooling. Each stage used a network with the same architecture but separate parameters to convert calendar time into a 768-dimensional temporal embedding ($10 \rightarrow 3072 \rightarrow 768$; S1.3).

In the first stage, the queries and keys were the pixel-level representations plus their corresponding temporal embedding, while the values were the pixel-level representations alone. One self-attention block updated the representations across images, using pre-layer normalization, eight attention heads of width 96, residual connections and a feed-forward MLP ($768 \rightarrow 3072 \rightarrow 768$) with GELU activation. Each updated representation therefore reflected the corresponding observation in the context of the other images in the sequence, while retaining one representation per image at each pixel.

In the second stage, a single learned 768-dimensional query, shared across all pixels and sequences, pooled the updated representations into one vector at each pixel through cross-attention. The keys were the updated representations from self-attention in the first stage plus the temporal embedding, while the values were the updated representations alone. Cross-attention with eight attention heads produced the pooled vector, which passed through a residual MLP ($768 \rightarrow 3072 \rightarrow 768$) and a linear bottleneck layer reducing its dimension from 768 to 128 to keep the data volume of the final product manageable.

### *S1.5 Training implementation*

We trained Landsat-LeJEPA on four NVIDIA H100 80 GB GPUs of a single node with distributed data parallelism (PyTorch 2.11, CUDA 12.6), using AdamW with a learning rate of $1 \times 10^{-4}$, a weight decay of $1 \times 10^{-3}$ and a global batch size of 128 samples (32 per GPU). Training ran for 240,000 steps, corresponding to 30.7 million training samples or about 32 draws per image on average, because images were sampled with replacement at every step (Section S1.1). The learning rate increased linearly during 500 warm-up steps, remained constant until step 200,000 and then decreased linearly to zero over the final 40,000 steps. We used bfloat16 mixed precision, except for SIGReg, which was computed in single precision. Gradients were clipped to a global norm of 1.0, and the random seed was fixed at 3072. At the sustained throughput of 2.4 steps per second measured when the four GPUs were not shared with other jobs, the 240,000 steps correspond to about 28 hours of training, or about 110 GPU-hours.

The intra- and cross-sequence prediction losses (Eq. 5) were averaged over the 768 dimensions of the image-level representations and all source images with an available target. The summarized representation map loss (Eq. 7) was averaged over the 128 dimensions of the summarized representations at each pixel. Pixel-level losses were then averaged over all pixels within the spatial overlap of the two crops, including comparisons made on each sequence’s pixel grid after resampling (Section S1.1). The constituent-prediction loss (Eq. 9) was averaged over the 768 dimensions of the pixel-level representations. Pixel-level losses were then averaged over all valid target observations included under the spatial overlap and sub-period restrictions described in Section S1.1, with each sequence serving as the source.

We computed SIGReg using the sketched Epps-Pulley statistic of Balestriero and LeCun (2025), with 17 integration points over $[0,3]$, a Gaussian weighting window and 1,024 random unit directions sampled at each training step. For image-level representations, SIGReg was computed across the batch separately at each sequence position and then averaged over positions and the two sequences. For summarized representation maps, it was computed across the batch separately at each pixel position and then averaged over the 256 positions and the two sequences. Statistics were aggregated across the GPUs, using 128 samples per batch distribution. We set $\lambda$ to 0.2, the only tunable hyperparameter for the Landsat-LeJEPA loss (Eq. 10). We conducted a pilot grid search over {0.05, 0.1, 0.2, 0.5, 0.8} on an earlier configuration of the model, in which 0.2 performed the best and no value led to collapse. This value lies within the range over which LeJEPA reports stable performance (0.001 to 0.5; Balestriero & LeCun, 2025).

## S2. Implementation details for experiments (Section 2.3)

### *S2.1 Reference dataset for land cover mapping*

We used the national land cover maps of the Republic of Korea provided by the Ministry of Climate, Energy and Environment (Table S1). The Level-1 products for 1989, 1999, 2010, and 2019 contain seven classes (built-up land, agricultural land, forest, grassland, wetland, barren land, and water) at a spatial resolution of 30 m. The Level-3 products for 2018, 2019, 2021, 2022, and 2023 contain 41 classes at 1 m, which we grouped into the seven Level-1 classes following the official classification hierarchy (Table S2). We aligned all products with the 30 m grid of the annual representation maps. We reprojected the Level-1 raster products using nearest-neighbor resampling. The Level-3 products for 2018 and 2019 were provided as 5 m rasters. To use a consistent raster resolution before aggregation, we also rasterized the 2021–2023 vector products at 5 m. We then aggregated the Level-3 rasters to the 30 m grid, assigning each output pixel the most frequent class within its area. The Level-1 products are used for the long-term evaluation of Section 2.3.1.

**Table S1** National land cover maps of the Republic of Korea used as reference datasets, with the spatial resolutions and acquisition periods of the source imagery used to produce each map.

| Year | Source imagery (spatial resolution; acquisition period) |
| --- | --- |
| **Level-1 product (originally 30 m resolution)** | |
| 1989 | Landsat 5 (30 m; 1987-1989) |
| 1999 | Landsat 5 (30 m; 1997-1999) |
| 2010 | Landsat 7 (30 m; 2008-2010) |
| 2019 | Landsat 8 (30 m; 2018-2019)<br>KOrea Multi-Purpose SATellite (KOMPSAT) 2 (1 m; 2018)<br>KOMPSAT 3A (1 m; 2018) |
| **Level-3 product (originally 1 m resolution)** | |
| 2018 | Aerial orthophoto (0.25 m; 2017-2018)<br>KOMPSAT 2 (1 m; 2018)<br>KOMPSAT 3 (0.7 m; 2018) |
| 2019 | Aerial orthophoto (0.25 m; 2018-2019)<br>KOMPSAT 2 (1 m; 2019)<br>KOMPSAT 3 (0.7 m; 2019) |
| 2021 | Aerial orthophoto (0.25 m; 2021)<br>KOMPSAT 3 (1 m; 2021) |
| 2022 | Aerial orthophoto (0.25 m; 2022)<br>KOMPSAT 3 (1 m; 2022) |
| 2023 | Aerial orthophoto (0.25 m; 2023)<br>CAS500-1 (0.55 m; 2023)<br>KOMPSAT 3 (1 m; 2023) |

**Table S2** Classification hierarchy and class codes of the national land cover maps of the Republic of Korea, comprising seven Level-1 classes, 22 Level-2 classes and 41 Level-3 classes.

| Level-1 (7 classes) | | Level-2 (22 classes) | | Level-3 (41 classes) | |
|---|---|---|---|---|---|
| **Class** | **Code** | **Class** | **Code** | **Class** | **Code** |
| Built-up land | 100 | Residential areas | 110 | Detached housing | 111 |
| | | | | Multi-unit housing | 112 |
| | | Industrial areas | 120 | Industrial facilities | 121 |
| | | Commercial areas | 130 | Commercial and business facilities | 131 |
| | | | | Mixed-use areas | 132 |
| | | Cultural, sports and recreational areas | 140 | Cultural, sports and recreational facilities | 141 |
| | | Transportation areas | 150 | Airports | 151 |
| | | | | Ports | 152 |
| | | | | Railways | 153 |
| | | | | Roads | 154 |
| | | | | Other transportation and communication facilities | 155 |
| | | Public facilities | 160 | Environmental infrastructure facilities | 161 |
| | | | | Educational and administrative facilities | 162 |
| | | | | Other public facilities | 163 |
| Agricultural land | 200 | Paddy fields | 210 | Consolidated paddy fields | 211 |
| | | | | Non-consolidated paddy fields | 212 |
| | | Upland fields | 220 | Consolidated upland fields | 221 |
| | | | | Non-consolidated upland fields | 222 |
| | | Protected cultivation | 230 | Protected cultivation | 231 |
| | | Orchards | 240 | Orchards | 241 |
| | | Other cultivated land | 250 | Livestock and aquaculture facilities | 251 |
| | | | | Other cultivated land | 252 |

| Level-1 (7 classes) | | Level-2 (22 classes) | | Level-3 (41 classes) | |
|---|---|---|---|---|---|
| **Class** | **Code** | **Class** | **Code** | **Class** | **Code** |
| Forest | 300 | Broadleaved forest | 310 | Broadleaved forest | 311 |
| | | Coniferous forest | 320 | Coniferous forest | 321 |
| | | Mixed forest | 330 | Mixed forest | 331 |
| Grassland | 400 | Natural grassland | 410 | Natural grassland | 411 |
| | | Artificial grassland | 420 | Golf courses | 421 |
| | | | | Cemeteries | 422 |
| | | | | Other grassland | 423 |
| Wetland | 500 | Inland wetlands | 510 | Inland wetlands | 511 |
| | | Coastal wetlands | 520 | Tidal flats | 521 |
| | | | | Salt pans | 522 |
| Barren land | 600 | Natural barren land | 610 | Beaches | 611 |
| | | | | Riverbanks | 612 |
| | | | | Exposed rock | 613 |
| | | Artificial barren land | 620 | Mining areas | 621 |
| | | | | Sports grounds | 622 |
| | | | | Other barren land | 623 |
| Water | 700 | Inland waters | 710 | Rivers | 711 |
| | | | | Lakes and reservoirs | 712 |
| | | Marine waters | 720 | Marine waters | 721 |

### *S2.2 Baseline inputs for comparison with Landsat-LeJEPA*

**Time-series spectral metrics.** We constructed the time-series spectral metrics described by Hansen et al. (2013), calculated separately for each calendar year without limiting the number of images. We used observations flagged as clear with positive surface reflectance in all six reflective bands. This criterion excluded observations flagged as water or snow, which Landsat-LeJEPA treated as valid observations (Section S1.1). For each of the six reflectance bands and the Normalized Difference Vegetation Index (NDVI), we calculated 17 metrics: seven percentile values, nine interval means and one temporal slope. The percentile values were the minimum, maximum, and $10^{th}$, $25^{th}$, $50^{th}$, $75^{th}$, and $90^{th}$ percentiles, calculated using linear interpolation. The nine intervals were [$90^{th}$, maximum], [$75^{th}$, $90^{th}$], [$50^{th}$, $75^{th}$], [$25^{th}$, $50^{th}$], [$10^{th}$, $25^{th}$], [$10^{th}$, $90^{th}$], [$25^{th}$, $75^{th}$], [$10^{th}$, maximum], and [minimum, maximum]. Each interval contributed one metric: the mean reflectance or NDVI of observations falling within that interval, including both boundaries. If an interval contained no observations, we used the midpoint of its boundaries. The temporal slope was estimated by ordinary least-squares regression against day of year. The six reflectance bands and NDVI therefore contributed 119 features. Before calculating the metrics, we normalized surface reflectance to a latitude-dependent reference solar zenith angle using the c-factor method and global Bidirectional Reflectance Distribution Function (BRDF) coefficients (Claverie et al., 2018; Roy et al., 2016b). Because viewing angles were unavailable, we assumed nadir viewing for both the observed and reference geometries and did not correct for differences in viewing angle. We then transformed Landsat 7 ETM+ reflectance to the Landsat 8 OLI reference using the ordinary least-squares coefficients of Roy et al. (2016a). We applied the same coefficients to Landsat 4/5 TM, treating TM as ETM+ for this transformation. After solar-zenith normalization, Landsat 8/9 underwent no additional sensor transformation.

**Time-series algorithm.** We used COntinuous monitoring of Land Disturbance (COLD; Zhu et al., 2020) to fit harmonic models to Landsat 4/5, 7 and 8/9 Collection 2 Level-2 Tier-1 and Tier-2 surface reflectance time series. COLD was run on the six reflective bands and the thermal band, as the algorithm requires, using all available observations without limiting the number of images. Quality screening followed the algorithm's own rules using the quality assessment band of Landsat imagery. We used pycold v0.1.2 with a change probability threshold of 0.99 and six consecutive anomalous observations required to confirm a change. We adapted the classification inputs of LCMAP, which uses time-series model coefficients and model-fitting errors with 1 July as the annual representative date (Xian et al., 2022). For each pixel and year, we selected the COLD segment covering 1 July or, if no segment covered that date, the segment whose center was closest to 1 July. For each reflectance band, we extracted the slope, six harmonic coefficients, the root-mean-square error of the fits, and the trend value on 1 July, calculated as the intercept plus the slope multiplied by the date. These nine features per band yielded 54 features per pixel and year. We excluded the thermal band and the ancillary terrain and wetland data used by LCMAP, retaining inputs derived from the same six reflective bands as Landsat-LeJEPA.

**Other foundation models.** We used the released annual embeddings of AlphaEarth Foundations (Brown et al., 2025), Temporal Embeddings of Surface Spectra for Earth Representation and Analysis (TESSERA; Feng et al., 2026), and the embedded seamless data (ESD; Chen et al., 2026). AlphaEarth Foundations and TESSERA provide embeddings at 10 m resolution, with 64 and 128 dimensions, respectively, whereas ESD provides embeddings at 30 m resolution with 72 dimensions. AlphaEarth Foundations learns from multiple data sources, including optical and thermal imagery, synthetic aperture radar (SAR), elevation, light detection and ranging (LiDAR), climate, gravity fields, land cover, and text-based information. Its architecture uses both spatial and temporal context. TESSERA summarizes Sentinel-1 radar and Sentinel-2 optical observations over a year independently at each pixel. It is trained to produce similar embeddings from different selections of observations for the same pixel and year. ESD is generated by harmonizing and fusing Landsat 5–9 and Moderate Resolution Imaging Spectroradiometer (MODIS) Terra observations, together with topographic information. It encodes each pixel’s annual time series using temporal convolutions and is trained to reconstruct surface reflectance and predict land cover and spectral indices. The products differ in temporal coverage. AlphaEarth Foundations and TESSERA are available from 2017, whereas ESD covers 2000-2024. All three products were therefore included in the short-term evaluation. Among these products, only ESD covered years included in the long-term evaluation, allowing comparison for transfer from 2019 to 2010.

### *S2.3 Training of land cover classifiers*

To construct training and test datasets for land cover mapping, we used five-fold spatial block cross-validation. We divided South Korea into 75 blocks of $50 \times 50 \text{ km}$ in UTM coordinates and assigned them to five folds (Figure S2). We used the same fold assignment for all reference land cover datasets. For each fold, we used its blocks for testing and the blocks of the remaining four folds for training, excluding training images within 3 km of the test blocks. Both datasets were sampled from the 955,897 images defined in Section S1.1, using only images covered by the reference land cover maps. To construct a class-balanced training dataset for each fold and reference dataset, we first collected at least 10,000 pixels per land cover class. Starting with the rarest class, we randomly selected images containing that class, with selection probabilities proportional to the number of pixels belonging to the class in each image. From each selected image, we collected up to 32 randomly selected pixels of every class present. Once we had collected at least 10,000 pixels of the rarest class, we proceeded to the next rarest class, retaining all previously collected pixels and selecting additional images only if that class had fewer than 10,000 pixels. Within each fold, each image was selected at most once, and the procedure continued until every class had at least 10,000 pixels. This procedure yielded 86,385-102,873 pixels from 811-1,113 images per fold and reference dataset. We then randomly selected 3,000 pixels per class from the collected pixels, producing a final class-balanced training dataset of 21,000 pixels, and repeated this selection three times per fold (Figure S2). For the test dataset, we randomly selected 20% of the labelled images in each test block and retained only the labelled pixels whose eight neighboring pixels in the reference map belonged to the same class (interior pixels). We excluded pixels at class boundaries because the reference maps themselves are often unstable there, and boundary pixels would therefore measure the delineation of the reference maps rather than the inputs. Across the five folds, this yielded 78,681-82,849 images and 12.0-14.0 million interior test pixels per reference dataset. Test sampling was performed independently for each reference dataset without class balancing, preserving the class imbalance of the reference maps (Figure S2). For each reference land cover dataset, the selected test images were kept fixed across all training years, inputs, and repetitions.

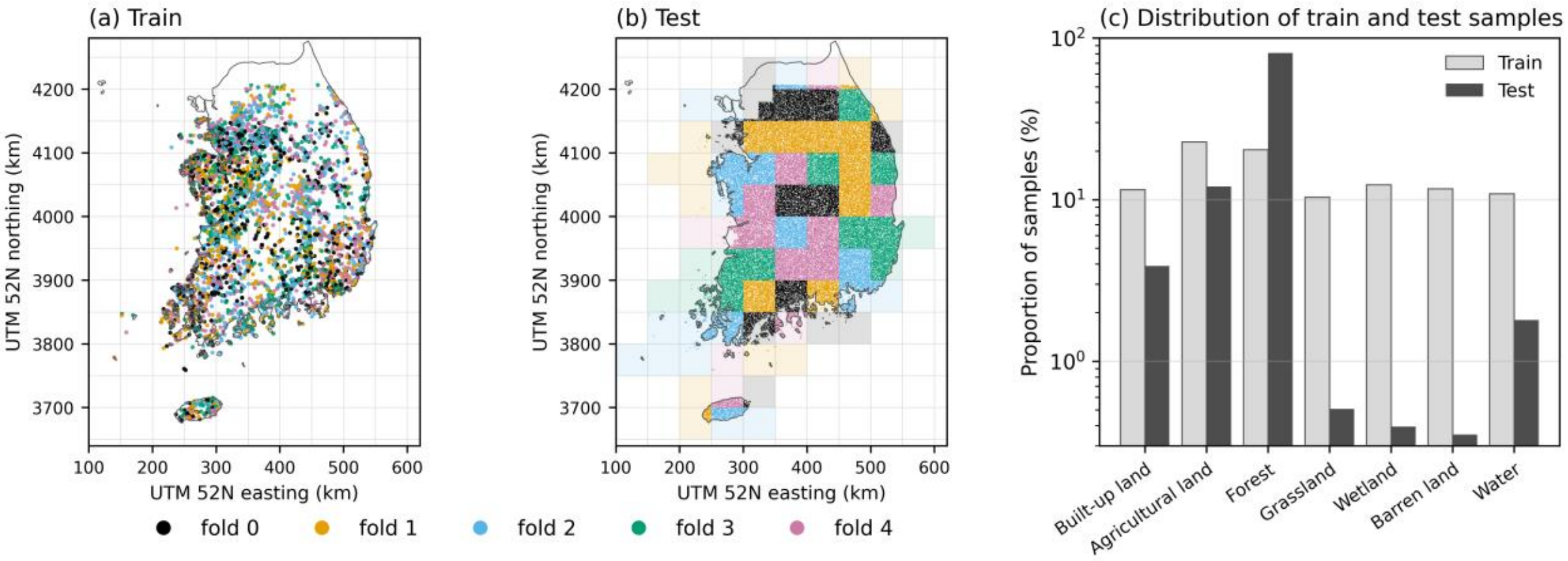

**Figure S2** Training and test datasets for land cover mapping, shown for the 2019 Level-1 land cover map as an example. (a) Centers of the images used to collect training pixels, colored by fold. (b) The 75 spatial blocks of $50 \times 50$ km, shaded by fold, and the centers of the test images, colored by fold. (c) Class proportions of the collected training pixels before the final class-balanced training selection and test pixels, averaged over the five folds.

To evaluate the representations using linear classifiers, we fitted softmax regression classifiers to the Landsat-LeJEPA representations and the baseline inputs described in Section S2.2. For each training and test combination, we retained only pixels with valid values for all compared inputs in both land cover reference datasets. Each input variable was standardized using the mean and standard deviation of the training pixels, and the same transformation was applied to the test pixels. We held out 20% of the training-year blocks for validation for each input, fold, and repetition, and fitted classifiers on the remaining blocks using seven L2 regularization strengths from $10^{-6}$ to 1, increasing by a factor of ten. We selected the strength yielding the highest validation macro-F1 and refitted the classifier on the training dataset. We fitted all softmax regression classifiers to convergence using the limited-memory Broyden-Fletcher-Goldfarb-Shanno (L-BFGS) algorithm (maximum absolute gradient below $10^{-6}$). For temporal transfer, the classifier and its feature-standardization parameters were applied unchanged to the test-year inputs. For each fold, the classifier was trained three times on independent draws of 3,000 training pixels per class from the training folds (the regularization strength being selected on 20 % of the training blocks held out within each draw) and evaluated on the fixed set of all test pixels of the held-out fold. The three scores were averaged to one score per fold, and all results are reported as the mean and standard deviation over the five folds.

### *S2.4 Image sampling for the satellite and orbital path tests*

For the satellite and path tests of Section 2.3.2, we randomly sampled 400 locations within the overlap of two adjacent Worldwide Reference System-2 (WRS-2) paths, each covering $16 \times 16$ pixels (Figure S3). The satellite test compared Landsat 5 with Landsat 7 in 1999-2011 and Landsat 7 with Landsat 8 in 2013-2023, using each satellite’s images from both paths. The path test compared the eastern and western paths of the same satellite: Landsat 5 in 1984-2011, Landsat 7 in 1999-2023, and Landsat 8 in 2013-2023. For each location and year, we generated Landsat-LeJEPA annual representation maps separately for each satellite or path following Section 2.2, requiring at least four input images per map. We also recomputed the baseline inputs for each satellite or path. The time-series spectral metrics were calculated from the images of that satellite or path only. For the satellite test, COLD was run separately on the full Tier 1 and Tier 2 time series of each satellite from 1983 to 2023 (Landsat 4 with Landsat 5 and Landsat 9 with Landsat 8) using pyxccd 0.0.5 with the change probability threshold and the number of consecutive anomalous observations of Section S2.2. For the path test, COLD was fitted to the Tier 1 observations of each path at each pixel, excluding pixels with fewer than 30 observations. We retained only locations and years for which both members of the comparison were available for Landsat-LeJEPA and all baseline inputs. This yielded 5,035 and 4,330 location-year pairs for the two satellite comparisons and 8,057, 6,179, and 3,930 for the three path comparisons, respectively (Figure S3).

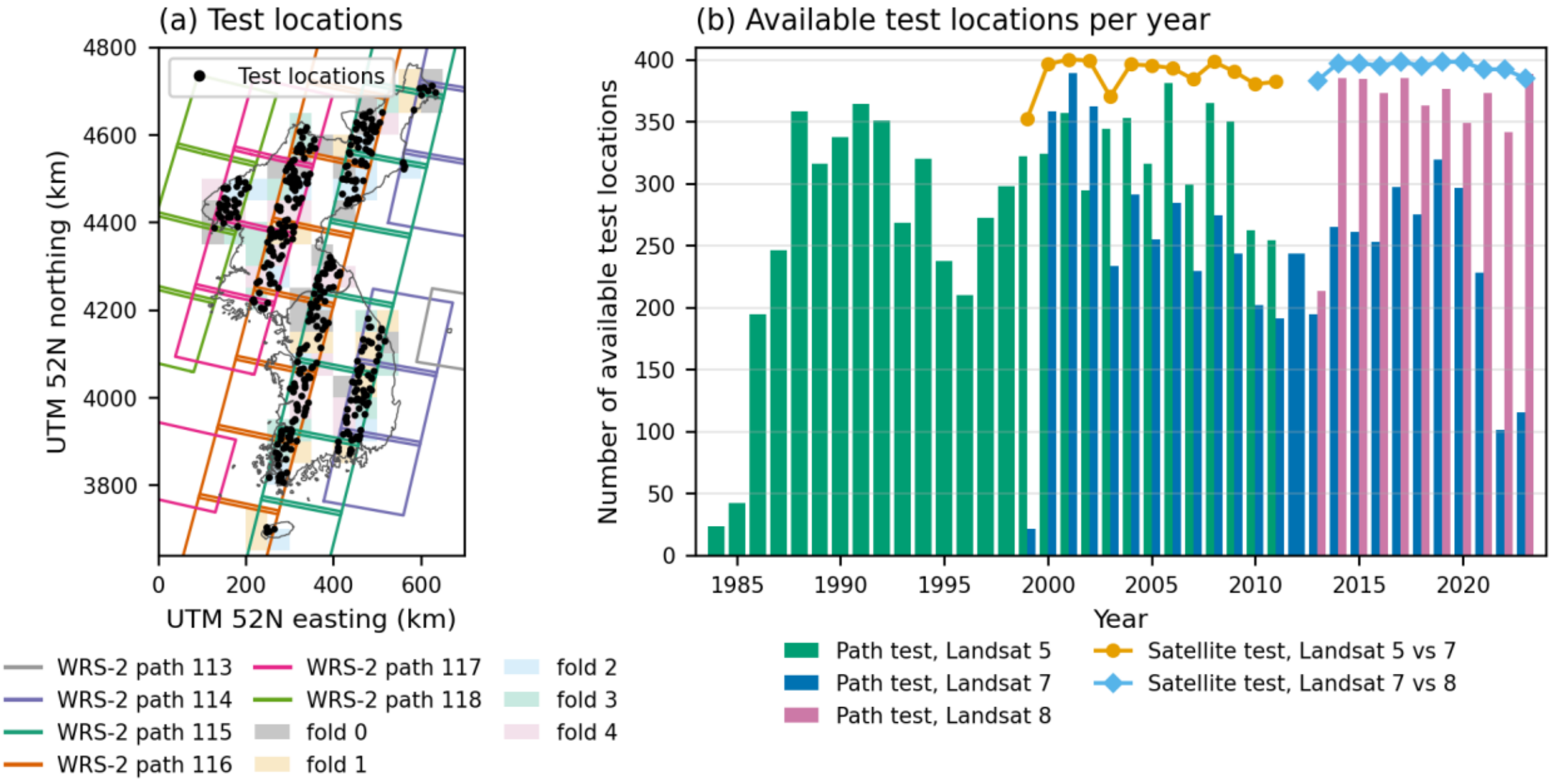

**Figure S3** Sample for the satellite and orbital path tests. (a) The 400 test locations shown over the outlines of the WRS-2 scenes covering the Korean Peninsula. (b) Number of test locations available per year after retaining only location–year for which both members of a comparison were available for Landsat-LeJEPA and for all baseline inputs: the two satellite tests (lines) and the path test of each satellite (bars).

# S3. Additional results

## *S3.1 Comparison of Landsat-LeJEPA to other foundation models*

Landsat-LeJEPA showed the smallest loss of accuracy on pixels whose land cover did not change in three of the four test years when classifiers trained using the 2023 Level-3 reference data were applied unchanged to 2022, 2021, 2019, and 2018 (Figure S4 and Table S3). On these pixels, macro-F1 decreased by 1.9–4.9 percentage points for Landsat-LeJEPA across the four test years, compared with 0.5–8.0 points for AlphaEarth Foundations, 3.5–6.0 points for TESSERA, and 1.1–5.2 points for ESD (Figure S4a). Over the longest transfer interval (2023 to 2018), macro-F1 decreased by 4.9, 6.4, 6.0, and 5.2 points, respectively. On pixels whose land cover changed, Landsat-LeJEPA showed the smallest decrease in 2018 and a slight increase (+0.1 points) in 2021 (Figure S4b). In 2018, macro-F1 decreased by 1.6 points for Landsat-LeJEPA, compared with 4.1 points for AlphaEarth Foundations, 2.6 points for TESSERA, and 2.1 points for ESD. In the per-class results for 2018, Landsat-LeJEPA showed the smallest decrease or the largest increase in F1 for agricultural land and wetland, ESD for grassland, TESSERA for built-up land, barren land, and water, and AlphaEarth Foundations for forest (Table S3). The largest per-class decrease occurred for wetland with all four inputs.

After transfer, Landsat-LeJEPA scored within 4.1 percentage points of the highest-scoring input on pixels whose land cover did not change and within 0.4 points on pixels whose land cover changed in every test year (Figure S4). On pixels whose land cover did not change, Landsat-LeJEPA without transfer consistently scored lower than TESSERA and AlphaEarth Foundations, and higher than ESD in every test year except 2023, when it scored 0.3 points lower. After transfer, AlphaEarth Foundations achieved the highest macro-F1 in 2022 and 2021 and TESSERA in 2019 and 2018. In 2018, Landsat-LeJEPA scored 3.8 points lower than TESSERA, 0.3 points lower than AlphaEarth Foundations, and 2.4 points higher than ESD (Figure S4a). On pixels whose land cover changed, Landsat-LeJEPA scored the highest after transfer in 2021 and 2018 and was within 0.4 points of the highest-scoring input in 2022 and 2019 (Figure S4b). In the per-class results for 2018, TESSERA had the highest F1 in five of the seven classes without transfer and in three classes after transfer, whereas Landsat-LeJEPA had the highest F1 in one class without transfer and in two classes after transfer (Table S3).

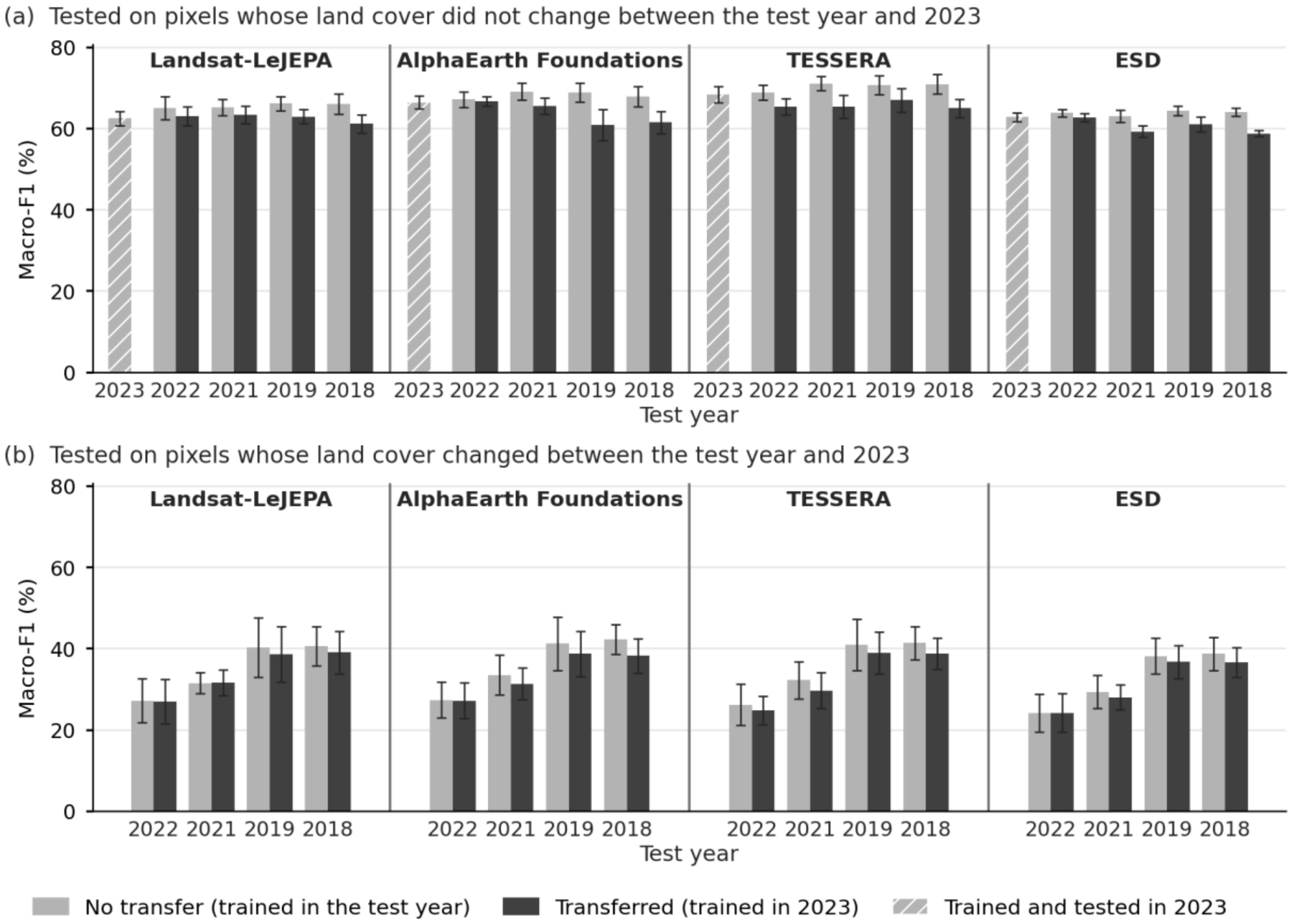

**Figure S4** Short-term temporal generalization of land cover classification. Classifiers trained using the 2023 Level-3 labels grouped into seven classes were transferred unchanged to 2022, 2021, 2019 (Level-3), and 2018 (dark bars) and compared with classifiers trained using the labels of each test year (light bars). Hatched bars show classifiers trained and tested in 2023. (a) Macro-F1 on test pixels assigned the same class in the test-year and 2023 reference maps. (b) Macro-F1 on test pixels assigned different classes in the test-year and 2023 reference maps. Landsat-LeJEPA is compared with the annual embeddings of AlphaEarth Foundations, TESSERA, and ESD. All classifiers are softmax regression. Error bars show $\pm 1$ standard deviation across the five spatial folds.

**Table S3** Land cover classification performance in 2018 without and with short-term transfer. Softmax regression classifiers were trained using the 2018 or 2023 Level-3 reference data grouped into seven classes and evaluated on the same test pixels of the 2018 Level-3 reference map. No transfer denotes classifiers trained using the 2018 reference data, Transferred denotes classifiers trained using the 2023 reference data, and Difference is Transferred minus No transfer. Values are class-specific F1 scores and macro-F1, the mean of the seven class-specific F1 scores, in % ± standard deviation over the five spatial folds. Differences are means ± standard deviations of the paired fold differences. The test pixels include pixels whose land cover changed, so macro-F1 differs from the values in Figure S4a. Bold marks, for each class and for macro-F1, the input whose F1 score decreased least or increased most after transfer.

| Class | | Landsat-LeJEPA | AlphaEarth Foundations | TESSERA | ESD |
| --- | --- | --- | --- | --- | --- |
| Built-up land | No transfer | 84.5±3.5 | 83.5±4.4 | 84.9±2.9 | 78.7±3.7 |
| | Transferred | 79.9±5.7 | 77.3±6.4 | 80.7±5.6 | 72.2±4.9 |
| | Difference | -4.6±3.3 | -6.2±2.3 | **-4.2±2.9** | -6.4±1.4 |
| Agricultural land | No transfer | 92.0±1.2 | 91.5±0.7 | 91.5±1.4 | 86.8±2.2 |
| | Transferred | 90.2±2.5 | 84.1±2.6 | 86.1±2.0 | 81.6±3.9 |
| | Difference | **-1.8±3.3** | -7.3±2.0 | -5.3±1.0 | -5.1±2.0 |
| Forest | No transfer | 95.4±0.3 | 97.2±0.6 | 98.0±0.2 | 98.2±0.5 |
| | Transferred | 93.5±1.2 | 97.7±0.7 | 97.1±0.6 | 98.1±0.5 |
| | Difference | -1.9±1.1 | **+0.4±0.8** | -0.9±0.5 | -0.1±0.2 |
| Grassland | No transfer | 29.6±2.4 | 35.0±0.9 | 37.2±1.3 | 32.3±2.2 |
| | Transferred | 23.7±2.6 | 23.8±2.7 | 27.6±2.0 | 27.8±2.9 |
| | Difference | -5.9±1.9 | -11.2±3.1 | -9.6±1.9 | **-4.5±1.6** |
| Wetland | No transfer | 47.6±13.3 | 46.3±11.6 | 50.9±9.0 | 28.6±7.0 |
| | Transferred | 37.2±13.1 | 32.1±11.9 | 35.0±8.2 | 17.9±3.7 |
| | Difference | **-10.5±4.3** | -14.2±4.3 | -15.9±7.3 | -10.7±5.5 |
| Barren land | No transfer | 17.7±4.2 | 22.7±6.8 | 31.2±5.8 | 30.8±4.4 |
| | Transferred | 14.9±5.8 | 20.7±3.2 | 29.9±7.4 | 27.4±3.7 |
| | Difference | -2.8±3.1 | -2.0±5.3 | **-1.3±2.3** | -3.4±2.5 |
| Water | No transfer | 90.2±2.9 | 92.7±0.7 | 93.9±1.2 | 89.7±3.1 |
| | Transferred | 85.0±7.4 | 90.0±2.1 | 93.3±1.5 | 84.6±4.5 |
| | Difference | -5.1±5.2 | -2.7±2.0 | **-0.6±0.8** | -5.1±2.5 |
| Macro-F1 | No transfer | 65.3±2.3 | 67.0±2.4 | 69.7±2.0 | 63.6±1.2 |
| | Transferred | 60.6±2.3 | 60.8±2.7 | 64.3±2.1 | 58.5±0.9 |
| | Difference | **-4.6±1.3** | -6.2±1.6 | -5.4±1.5 | -5.1±0.6 |